\documentclass{article} 
\usepackage{iclr2027_conference,times}

\usepackage{amsmath,amsfonts,bm}

\def\eqref#1{equation~\ref{#1}}

\def\1{\bm{1}}

\DeclareMathAlphabet{\mathsfit}{\encodingdefault}{\sfdefault}{m}{sl}
\SetMathAlphabet{\mathsfit}{bold}{\encodingdefault}{\sfdefault}{bx}{n}

\newcommand{\sigmoid}{\sigma}

\usepackage{hyperref}
\usepackage{url}
\usepackage{booktabs,multirow,array}
\usepackage{graphicx}
\usepackage{algorithm}
\usepackage[noend]{algpseudocode}
\usepackage{natbib}
\usepackage[table]{xcolor}   

\usepackage{subcaption}

\makeatletter
\newcommand{\rowbg}[2][\textwidth]{%
  \rlap{\raisebox{0pt}[0pt][0pt]{\color{#2}%
    \rule[-\dp\@arstrutbox]{#1}{\dimexpr\ht\@arstrutbox+\dp\@arstrutbox\relax}}}%
  \ignorespaces}
\makeatother

\usepackage[most]{tcolorbox}

\newtcolorbox{researchquestion}{
    colback=gray!10,
    colframe=black,
    boxrule=0.8pt,
    fontupper=\itshape,
    halign=center,
    width=0.8\linewidth,
}

\usepackage{amsmath,amsthm,amssymb}
\usepackage{wrapfig}
\theoremstyle{plain}
\newtheorem{theorem}{Theorem}[section]
\newtheorem{proposition}[theorem]{Proposition}
\newtheorem{lemma}[theorem]{Lemma}
\newtheorem{corollary}[theorem]{Corollary}

\title{KKT-DPO: Direct Preference Optimization with Optimality-Derived Per-Prompt $\beta$}

\makeatletter
\newcommand{\iclrfootnotetext}[2]{%
  \protected@xdef\@thanks{\@thanks\protect\footnotetext[#1]{#2}}%
}
\makeatother

\author{%
Minming Ye$^{1,2,*,\dagger}$%
\iclrfootnotetext{1}{Intern at Amap, Alibaba Group. $^{\dagger}$Equal contribution. $^{\ddagger}$Project lead. $^{\S}$Corresponding author.}%
\quad Chen Yang$^{2,\dagger}$%
\quad Pengbo Zhang$^{2,\ddagger}$%
\quad Yue Liu$^{2,\S}$%
\\
\normalfont$^{1}$Shanghai Jiao Tong University\quad$^{2}$Amap, Alibaba Group\\
{\normalfont\small\texttt{leaf\_cs@sjtu.edu.cn}$^{1}$\quad\texttt{\{yc403325, pengbo.zpb, yue.liu\}@alibaba-inc.com}$^{2}$}%
}

\iclrfinalcopy 

\begin{document}
\maketitle

\begin{abstract}
Direct Preference Optimization (DPO) aligns large language models (LLMs) with human
preferences using a coefficient $\beta$ that controls deviation from a reference model but is fixed across prompts. Existing dynamic methods adjust $\beta$ across batches, pairs, or prompts using method-specific signals, rather than deriving it from the optimization problem. In this paper, we study a per-prompt KL-constrained formulation, in which each prompt has its own multiplier $\beta_i$, and characterize the optimal $\beta_i$ through the KKT conditions. We show that the optimal multiplier decomposes into the product of the \textit{reward standard deviation} under the reference model and a \textit{dimensionless factor} determined by the standardized reward distribution and the KL budget. When prompts share the same standardized reward distribution, their optimal multipliers are proportional to their reward standard deviations. This suggests that the reward standard deviations determine how the optimal multipliers differ across prompts, and that an anchor sets the overall level. Based on this, we propose \textbf{KKT-DPO}, which approximates the relative reward standard deviations using responses sampled from the reference policy and scored by policy-to-reference log-ratios under a lagged policy snapshot. It then uses a coefficient tuned for vanilla DPO as a practical anchor to set the absolute multiplier.
Experiments show that KKT-DPO attains the best performance among the baselines on the AlpacaEval and Arena-Hard and improves over DPO on reasoning, mathematics, coding, and instruction-following tasks, demonstrating that our per-prompt coefficients derived from the optimality conditions are effective.
\end{abstract}

\section{Introduction}

Aligning large language models with human preferences is central to building reliable systems \citep{christiano2017deep,ziegler2019fine,stiennon2020learning}. Reinforcement learning from human feedback (RLHF) formulates alignment as reward maximization and solves the resulting problem with policy optimization algorithms such as PPO \citep{ouyang2022training,schulman2017ppo}. The RLHF objective balances a learned reward against a KL penalty that keeps the policy close to a reference model, where the coefficient $\beta$ controls the strength of this regularization. Despite its effectiveness, RLHF requires a multi-stage pipeline and costly online optimization. Moreover, optimizing against an imperfect reward model can lead to over-optimization \citep{gao2023scaling}.

Direct Preference Optimization (DPO) avoids explicit reward-model training and online policy optimization by reparameterizing the optimum of a KL-regularized objective \citep{rafailov2023dpo}. It trains directly on offline preference pairs through policy-to-reference log-ratios, and has become a widely used approach for preference alignment \citep{jiang2024mixtralexperts,dubois2023alpacafarm}.

However, a limitation of vanilla DPO is that it uses a single global coefficient $\beta$ for all prompts, which can make the KL--reward trade-off too weak for some prompts and too strong for others. Recent work therefore makes the coefficient dynamic. $\beta$-DPO adjusts one coefficient per batch using the batch mean of the implicit reward margin and filters examples with the same statistic \citep{wu2024betadpo}. $\varepsilon$-DPO selects among several candidate coefficients for each preference pair according to how a small perturbation of the coefficient changes the preference logit \citep{lee2025epsilon}. MallowsPO rescales the coefficient with a prompt-level dispersion index derived from a Mallows ranking model and estimated from reference-model uncertainty \citep{qiu2025mallowspo}. More discussion on related work is detailed in Appendix~\ref{sec:related}.
These methods show that a dynamic coefficient can be useful, but they rely on method-specific signals rather than on the optimality conditions of the underlying constrained optimization problem. This raises a more fundamental question:

\begin{center}
\begin{researchquestion}
What determines the theoretically optimal $\beta$ for each prompt?
\end{researchquestion}
\end{center}

In this paper, we study a KL-constrained formulation of preference alignment in which the divergence budget is imposed separately at each prompt, and we interpret $\beta_i$ as the Lagrange multiplier associated with prompt $x_i$. Under a common per-prompt budget, the KKT conditions uniquely characterize the optimal multiplier $\beta_i^\star$ for each prompt. We further show that, for this per-prompt problem, $\beta_i^\star$ is invariant to reward translation and positively homogeneous of degree one in the reward, which yields the exact decomposition
$\beta_i^\star=\sigma_i\Phi_i$,
where $\sigma_i$ is the reward standard deviation under the reference model and $\Phi_i$ is a dimensionless factor that depends only on the standardized reward distribution and the budget. When
prompts share the same standardized reward distribution, their optimal multipliers are
proportional to their reward standard deviations. The reward standard deviations therefore determine how the optimal multipliers differ across prompts, while a common factor sets the overall level.

Based on this insight, we propose \textbf{KKT-DPO}, which turns the decomposition $\beta_i^\star=\sigma_i\Phi_i$ into a per-prompt coefficient that can be computed during training. Since the budget that determines $\Phi_i$ is not specified in practice, KKT-DPO sets the overall level by assigning the
coefficient $\beta_{\mathrm{anchor}}$ already tuned for vanilla DPO to the prompt with the
median reward standard deviation. Under the DPO reward
reparameterization, the standard deviation of the policy-to-reference log-ratio over
responses sampled from the reference model is proportional to $\sigma_i$. We therefore relate $\sigma_i$ to DPO's implicit reward parameterization without introducing a reward model. In particular, KKT-DPO draws a
fixed set of responses from the reference model once before training and scores them
under a lagged policy snapshot, which stabilizes both the estimates and training. The resulting per-prompt estimates determine coefficients $\beta_i$ in KKT-DPO relative to $\beta_{\mathrm{anchor}}$ during training.

Experiments show that KKT-DPO with per-prompt $\beta_i$ achieves the best performance on AlpacaEval and Arena-Hard benchmarks among the compared baselines, and consistently outperforms DPO on reasoning, mathematics, coding, and instruction-following tasks. Ablations further show that both reference-policy sampling and policy-to-reference scoring are essential to the estimator. Finally, the divergence analysis further shows that the per-prompt coefficients flatten the dependence of realized KL on the estimated reward standard deviation. These results demonstrate that our per-prompt coefficients derived from the optimality conditions are effective.

Our contributions are threefold:
\begin{itemize}
    \item We identify the DPO coefficient as the Lagrange multiplier of a per-prompt KL
    constraint, show that the KKT conditions determine it uniquely, and decompose it into the product of the \textit{reward standard deviation} under the reference model and a \textit{dimensionless factor}. Prompts with the same standardized reward distribution therefore carry proportional multipliers (Sections~\ref{sec:kkt} and~\ref{sec:homogeneity}).
    \item We propose \textbf{KKT-DPO}, which estimates the reward standard deviation from policy-to-reference log-ratios over reference-policy samples scored under a lagged snapshot, and anchors the median prompt at the coefficient already tuned for vanilla DPO (Section~\ref{sec:method}).
    \item Experiments show that KKT-DPO achieves the best performance on the open-ended benchmarks among the compared baselines, and outperforms DPO across reasoning, mathematics, coding, and instruction-following tasks. Ablations and divergence analysis further demonstrate that our per-prompt coefficients derived from the optimality conditions are effective (Section~\ref{sec:exp}).
\end{itemize}

\section{Preliminaries}
\label{sec:prelim}

\subsection{KL-constrained preference alignment}

Let $\mathcal X$ and $\mathcal Y$ denote the prompt and response spaces, respectively. Let
$\mathcal D$ be a distribution over prompts, let $\pi(\cdot\mid x)$ be a policy model, let
$\pi_{\mathrm{ref}}(\cdot\mid x)$ be the reference model, and let
$r:\mathcal X\times\mathcal Y\rightarrow\mathbb R$ be the reward function. The standard preference alignment maximizes the expected reward under a budget on the average divergence from the reference model,
\begin{equation}
\begin{aligned}
\max_{\pi}\quad
& \mathbb E_{x\sim\mathcal D}
  \mathbb E_{y\sim\pi(\cdot\mid x)}
  \left[r(x,y)\right] \\
\text{s.t.}\quad
& \mathbb E_{x\sim\mathcal D}
  \left[
  D_{\mathrm{KL}}\left(
  \pi(\cdot\mid x)
  \,\middle\|\,
  \pi_{\mathrm{ref}}(\cdot\mid x)
  \right)
  \right]
  \le \overline{K},
\end{aligned}
\label{eq:global-kl-constraint}
\end{equation}
where $D_{\mathrm{KL}}$ denotes the KL divergence and $\overline{K}$ is the average KL budget.
The Lagrangian relaxation of Eq.~\ref{eq:global-kl-constraint} introduces a single multiplier
$\beta\geq 0$ for the average constraint, and for any $\beta>0$ maximizing the Lagrangian with
respect to $\pi$ yields the unique optimal policy
\begin{equation}
\pi_{\beta}(y\mid x)
=
\frac{
\pi_{\mathrm{ref}}(y\mid x)
\exp\left(\frac{r(x,y)}{\beta}\right)
}{
Z_{\beta}(x)
},
\qquad
Z_{\beta}(x)
=
\sum_{y'\in\mathcal Y}
\pi_{\mathrm{ref}}(y'\mid x)
\exp\left(\frac{r(x,y')}{\beta}\right),
\label{eq:rlhf-tilted}
\end{equation}
where $Z_{\beta}(x)$ is the normalization constant
\citep{peters2010reps,abdolmaleki2018mpo,korbak2022reinforcement}. The multiplier $\beta$ controls the strength of the KL penalty that keeps the policy close to the reference model.

\subsection{Direct preference optimization}

DPO represents the reward implicitly through the policy-to-reference log-ratio induced by
Eq.~\ref{eq:rlhf-tilted} \citep{rafailov2023dpo}. Inverting that expression gives
\begin{equation}
r(x,y)
=
\beta
\log
\frac{\pi_{\beta}(y\mid x)}{\pi_{\mathrm{ref}}(y\mid x)}
+
\beta\log Z_{\beta}(x).
\label{eq:dpo-reward}
\end{equation}
Replacing $\pi_{\beta}$ with a parameterized policy $\pi_{\theta}$ defines the implicit reward
$\hat r_{\theta}(x,y)=\beta\log\bigl(\pi_{\theta}(y\mid x)/\pi_{\mathrm{ref}}(y\mid x)\bigr)$,
which differs from $r(x,y)$ by the response-independent term $\beta\log Z_{\beta}(x)$. Under the
Bradley--Terry preference model \citep{allan1952bt}, preference probabilities depend only on
reward differences, and that term therefore cancels between the preferred response $y_w$ and the
rejected response $y_l$. Given a preference dataset
$\mathcal D_{\mathrm{pref}}=\{(x,y_w,y_l)\}$, DPO minimizes
\begin{equation}
\mathcal L_{\mathrm{DPO}}(\theta)
=
-
\mathbb E_{(x,y_w,y_l)\sim\mathcal D_{\mathrm{pref}}}
\left[
\log\sigmoid\left(
\beta
\left[
\log
\frac{\pi_{\theta}(y_w\mid x)}{\pi_{\mathrm{ref}}(y_w\mid x)}
-
\log
\frac{\pi_{\theta}(y_l\mid x)}{\pi_{\mathrm{ref}}(y_l\mid x)}
\right]
\right)
\right],
\label{eq:dpo-loss}
\end{equation}
where $\pi_{\theta}$ is the policy being optimized and $\sigmoid(\cdot)$ denotes the logistic
sigmoid. The coefficient $\beta$ in Eq.~\ref{eq:dpo-loss} therefore plays the role of the KL multiplier associated with the averaged constraint in Eq.~\ref{eq:global-kl-constraint}, and vanilla DPO fixes a single shared value across prompts. In Section~\ref{sec:theory}, we index the prompts as $x_1,\dots,x_n$, replace the average constraint with a constraint at each prompt, and determine the corresponding optimal per-prompt multipliers.

\section{The optimal per-prompt multiplier}
\label{sec:theory}

In this section, we study a prompt-level KL-constrained view of preference alignment, in which the averaged KL budget in Eq.~\ref{eq:global-kl-constraint} is replaced by a budget imposed separately at each prompt. The per-prompt problem has a separate Lagrange multiplier $\beta_i$ for each prompt $x_i$. Section~\ref{sec:kkt} determines the unique optimal
multiplier, and Section~\ref{sec:homogeneity} shows that it can be decomposed into the product of the reward standard deviation under the reference model and a dimensionless factor.

\subsection{Determination by the KKT conditions}
\label{sec:kkt}

The average constraint in Eq.~\ref{eq:global-kl-constraint} couples the prompts through a shared divergence budget, increasing divergence at one prompt leaves less budget for the others. We impose the budget at each prompt, which removes the
coupling and leaves both the objective and the constraints separable in $\pi(\cdot\mid x_i)$. The problem therefore decomposes into independent per-prompt subproblems.

Assume that $\mathcal Y$ is finite, $\pi_{\mathrm{ref}}(\cdot\mid x)$ has full support, and $r(x,\cdot)$ is not constant on that support. For each prompt $x_i$, consider the per-prompt
KL-constrained problem
\begin{equation}
\max_{\pi(\cdot\mid x_i)}\quad \mathbb E_{y\sim\pi(\cdot\mid x_i)}
  \left[r(x_i,y)\right] \qquad
\text{s.t.}\quad D_{\mathrm{KL}}\left(
  \pi(\cdot\mid x_i)
  \,\middle\|\,
  \pi_{\mathrm{ref}}(\cdot\mid x_i)
  \right)
  \leq K,
\label{eq:per-prompt-kl-constraint}
\end{equation}
where $K$ is the common per-prompt KL budget. We use a common upper bound as a task-agnostic default when task-specific divergence tolerances are unspecified. This provides independent divergence bounds while still permitting prompt dependent reward scales and optimal policies. In Appendix~\ref{app:comparison_of_KL_budget_formulations}, we compare different budget formulations. Let $\beta_i\geq 0$ be the Lagrange multiplier
associated with the KL constraint at $x_i$, and let $\lambda_i$ be the multiplier associated with
normalization. The Lagrangian is
\begin{equation}
\begin{aligned}
\mathcal L_i(\pi,\beta_i,\lambda_i)
={}&
\mathbb E_{y\sim\pi(\cdot\mid x_i)}
\left[r(x_i,y)\right] \\
&-
\beta_i
\left[
D_{\mathrm{KL}}\left(
\pi(\cdot\mid x_i)
\,\middle\|\,
\pi_{\mathrm{ref}}(\cdot\mid x_i)
\right)
-K
\right] \\
&-
\lambda_i
\left[
\sum_{y\in\mathcal Y}\pi(y\mid x_i)-1
\right].
\end{aligned}
\label{eq:lagrangian}
\end{equation}
For $K>0$, the feasible set is convex, the objective is linear in $\pi(\cdot\mid x_i)$, and $\pi_{\mathrm{ref}}(\cdot\mid x_i)$ is strictly feasible because its KL divergence to itself is zero. Hence Slater's condition holds, and the KKT conditions are necessary and sufficient for optimality \citep{boyd2004convex}.

For $\beta_i>0$, stationarity of Eq.~\ref{eq:lagrangian} yields the exponentially tilted policy of
Eq.~\ref{eq:rlhf-tilted} with $\beta_i$ in place of $\beta$, where $\lambda_i$ is determined by
normalization and contributes only the constant $Z_{\beta_i}(x_i)$. We denote this full-support
policy by $\pi_{\beta_i}(\cdot\mid x_i)$. After imposing stationarity and normalization, the
remaining KKT conditions governing $\beta_i$ are
\begin{equation}
\begin{aligned}
\beta_i
&\geq 0
&&\quad\text{(dual feasibility)}\\
D_{\mathrm{KL}}\left(
\pi_{\beta_i}(\cdot\mid x_i)
\,\middle\|\,
\pi_{\mathrm{ref}}(\cdot\mid x_i)
\right)
&\leq K
&&\quad\text{(primal feasibility)}\\
\beta_i\left[
D_{\mathrm{KL}}\left(
\pi_{\beta_i}(\cdot\mid x_i)
\,\middle\|\,
\pi_{\mathrm{ref}}(\cdot\mid x_i)
\right)-K
\right]
&=0
&&\quad\text{(complementary slackness)}.
\end{aligned}
\label{eq:kkt}
\end{equation}

Let $K_{\max}(x_i)$ denote the minimum divergence from $\pi_{\mathrm{ref}}(\cdot\mid x_i)$ among
policies that maximize the expected reward at $x_i$. The next lemma shows that the KL divergence of
the exponentially tilted policy depends on the reward only through its law under the reference model
and gives the monotonicity and range properties needed to determine $\beta_i$.

\begin{lemma}
\label{lem:mono}
Fix a prompt $x$, adopt the assumptions of Section~\ref{sec:kkt}, and let $K_{\max}(x)$ be as
defined there.
\begin{enumerate}
\item[(i)] $D_{\mathrm{KL}}(\pi_\beta(\cdot\mid x)\,\|\,\pi_{\mathrm{ref}}(\cdot\mid x))$ depends on
the reward only through the distribution of $r(x,y)$ induced by $y\sim\pi_{\mathrm{ref}}(\cdot\mid x)$;
\item[(ii)] the divergence is continuous and strictly decreasing in $\beta\in(0,\infty)$, with
limits $K_{\max}(x)$ as $\beta\to0^+$ and $0$ as $\beta\to\infty$, and it is therefore a bijection
from $(0,\infty)$ onto $(0,K_{\max}(x))$;
\item[(iii)] $0<K_{\max}(x)<\infty$, where positivity follows from the nonconstancy of $r(x,\cdot)$
and finiteness from the full support of $\pi_{\mathrm{ref}}(\cdot\mid x)$.
\end{enumerate}
\end{lemma}

The proof is given in Appendix~\ref{app:mono}. For $K\geq K_{\max}(x_i)$, a reward-maximizing policy
is feasible and the optimal multiplier is zero. At $K=K_{\max}(x_i)$, the minimum-divergence
reward-maximizing policy makes the constraint tight while the multiplier remains zero.

We therefore focus on the nontrivial regime $0<K<K_{\max}(x_i)$. If $\beta_i=0$, the KL term drops out of Eq.~\ref{eq:lagrangian}, so maximizing the Lagrangian selects only reward-maximizing policies, all of which are infeasible in this regime. Hence $\beta_i^\star>0$, and complementary slackness in Eq.~\ref{eq:kkt} implies that the KL constraint is active. Lemma~\ref{lem:mono}(ii) then shows that this active constraint uniquely determines $\beta_i^\star$.

\begin{proposition}[Optimal multiplier]
\label{prop:char}
Let $0<K<K_{\max}(x_i)$. The optimal multiplier $\beta_i^\star$ of
Eq.~\ref{eq:per-prompt-kl-constraint} is the unique $\beta>0$ satisfying
\begin{equation}
D_{\mathrm{KL}}\left(
\pi_{\beta}(\cdot\mid x_i)
\,\middle\|\,
\pi_{\mathrm{ref}}(\cdot\mid x_i)
\right)
=K,
\label{eq:char}
\end{equation}
and the optimal policy at $x_i$ is $\pi_{\beta_i^\star}(\cdot\mid x_i)$.
\end{proposition}

The proof is given in Appendix~\ref{app:propchar}. By Lemma~\ref{lem:mono}(i), the solution $\beta_i^\star$ depends on the reward only through its distribution under the reference policy, together with the budget. We therefore write $\beta^\star[\cdot]$ for the map from a reward function to this solution, so that $\beta_i^\star=\beta^\star[r(x_i,\cdot)]$.

\subsection{Decomposition by positive homogeneity}
\label{sec:homogeneity}

The policy in Eq.~\ref{eq:rlhf-tilted} is invariant under the reward translation $r\mapsto r+c$ and
under the joint rescaling $(r,\beta)\mapsto(ar,a\beta)$ for any $a>0$. The divergence at
$(ar+c,a\beta)$ therefore equals the divergence at $(r,\beta)$, and Lemma~\ref{lem:mono}(ii) shows
that $K_{\max}(x_i)$ is unchanged as well. Uniqueness in Proposition~\ref{prop:char} then gives, for
every $c\in\mathbb R$ and $a>0$,
\begin{equation}
\beta^\star[r+c]
=
\beta^\star[r],
\qquad
\beta^\star[ar]
=
a\,\beta^\star[r].
\label{eq:homog}
\end{equation}
The optimal multiplier is thus invariant to reward translation and positively homogeneous of degree
one in the reward.

Let $\mu_i$ and $\sigma_i$ denote the mean and standard deviation of $r(x_i,y)$ under
$y\sim\pi_{\mathrm{ref}}(\cdot\mid x_i)$, respectively. Full support of the reference model and
nonconstancy of the reward imply $\sigma_i>0$, and the standardized reward is
\begin{equation}
\tilde r_i(y)
:=
\frac{r(x_i,y)-\mu_i}{\sigma_i}.
\label{eq:standardized}
\end{equation}

\begin{proposition}[Multiplier decomposition]
\label{prop:decomp}
Let $0<K<K_{\max}(x_i)$. Then
\begin{equation}
\beta_i^\star
=
\sigma_i\,\Phi_i,
\qquad
\Phi_i
:=
\beta^\star[\tilde r_i].
\label{eq:decomp}
\end{equation}
\end{proposition}

Proposition~\ref{prop:decomp} follows by applying Eq.~\ref{eq:homog} to
$r(x_i,\cdot)=\mu_i+\sigma_i\tilde r_i$. Translation invariance gives
$\beta_i^\star=\beta^\star[\sigma_i\tilde r_i]$, and homogeneity then gives
$\beta_i^\star=\sigma_i\beta^\star[\tilde r_i]=\sigma_i\Phi_i$. The factor $\sigma_i$ is the reward standard deviation
under the reference model, whereas $\Phi_i$ is dimensionless and depends only on the standardized
reward distribution and the budget. Since $K_{\max}(x_i)$ is the limit of the divergence as $\beta\to0^+$, it too depends on the reward
only through its law under the reference model, and by the invariance above it is unchanged by
translation and rescaling. It therefore depends only on the standardized reward distribution.

\begin{corollary}[Cross-prompt proportionality]
\label{cor:ratio}
Let $x_i$ and $x_j$ have the same standardized reward distribution under their respective reference
models, that is, let the two reward distributions differ only in location and scale. Then
$K_{\max}(x_i)=K_{\max}(x_j)$, and for any budget $0<K<K_{\max}(x_i)$,
\begin{equation}
\Phi_i=\Phi_j,
\qquad
\frac{\beta_i^\star}{\beta_j^\star}
=
\frac{\sigma_i}{\sigma_j}.
\label{eq:ratio}
\end{equation}
\end{corollary}

Corollary~\ref{cor:ratio} gives a sufficient condition under which the reward standard deviations
determine the ratios of the optimal multipliers exactly. Appendix~\ref{app:standardized-shape}
reports an empirical study showing that standardized reward distributions are similar across prompts
under the reference policy, which supports treating $\Phi$ as approximately shared. The remaining
factor $\Phi$ is fixed by the budget, which is not specified in practice. Section~\ref{sec:method}
therefore recovers these ratios from estimated reward standard deviations and sets the overall level
by assigning an anchor to the prompt with the median estimate.

\begin{figure}[t]
    \centering
    \includegraphics[width=\linewidth]{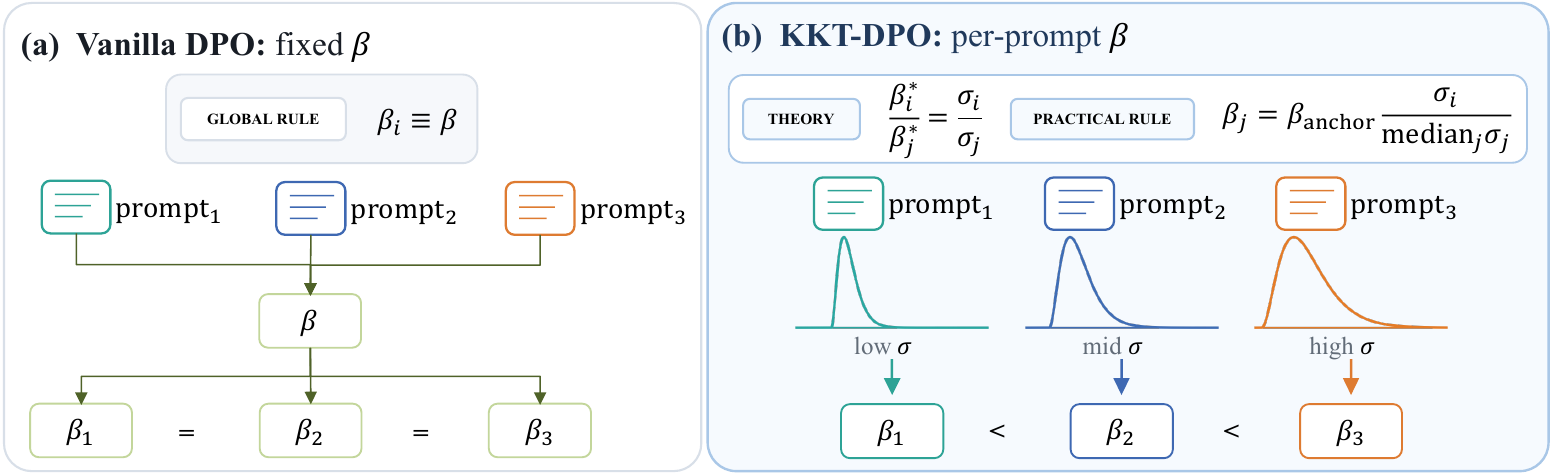}
    \caption{Comparison of KKT-DPO and Vanilla DPO. Vanilla DPO uses a fixed $\beta$ across prompts, whereas KKT-DPO assigns per-prompt $\beta_i$ proportional to reward standard deviations.}
    \label{fig:pipeline}
\end{figure}

\section{KKT-DPO}
\label{sec:method}

In this section, we turn Proposition~\ref{prop:decomp} into a training procedure.
Figure~\ref{fig:pipeline} contrasts the shared coefficient in vanilla DPO with the per-prompt
coefficients in KKT-DPO, which follow the ratios of the reward standard deviations together with an
anchor at the median. These ratios are exact under the condition in Corollary~\ref{cor:ratio}.
Section~\ref{sec:anchor} fixes the overall level, Section~\ref{sec:estimate} expresses the reward
standard deviation through policy-to-reference log-ratios, and Section~\ref{sec:rule} estimates it
from a lagged policy snapshot and defines the per-prompt objective.

\subsection{Median anchoring}
\label{sec:anchor}

Corollary~\ref{cor:ratio} determines the ratios of the optimal multipliers but leaves their overall
level unspecified. We take the coefficient $\beta_{\mathrm{anchor}}$ already tuned for vanilla DPO as
this level and assign it to the prompt with the median reward standard deviation, which gives
\begin{equation}
\beta_i
=
\beta_{\mathrm{anchor}}
\frac{\sigma_i}
{\operatorname{median}_j \sigma_j}.
\label{eq:anchor}
\end{equation}
When all prompts have the same reward standard deviation under the reference model,
Eq.~\ref{eq:anchor} assigns $\beta_{\mathrm{anchor}}$ to every prompt and recovers vanilla DPO.

\subsection{Estimation from policy-to-reference log-ratios}
\label{sec:estimate}

Evaluating $\sigma_i$ requires responses sampled from $\pi_{\mathrm{ref}}(\cdot\mid x_i)$ and scored
by the unobserved reward function. We use the implicit reward in Eq.~\ref{eq:dpo-reward} instead. Let
$\pi_\tau$ denote the policy in Eq.~\ref{eq:rlhf-tilted} at coefficient $\tau>0$. Its implicit reward
differs from $r(x_i,\cdot)$ by the response-independent term $\tau\log Z_\tau(x_i)$, which drops out
of the standard deviation across responses,
\begin{equation}
\sigma_i
=
\tau
\operatorname{sd}_{y\sim\pi_{\mathrm{ref}}(\cdot\mid x_i)}
\left[
\log
\frac{\pi_\tau(y\mid x_i)}
{\pi_{\mathrm{ref}}(y\mid x_i)}
\right].
\label{eq:sigma-s}
\end{equation}
A single $\tau$ is shared by all prompts and therefore cancels from the ratio in
Eq.~\ref{eq:anchor}. The standard deviation of the policy-to-reference log-ratio therefore supplies the quantity required by the allocation.

\subsection{The per-prompt objective}
\label{sec:rule}

The policy $\pi_\tau$ in Eq.~\ref{eq:sigma-s} is unavailable because it depends on the unobserved
reward function. We approximate its policy-to-reference log-ratios with a lagged policy snapshot
$\bar\pi$, where a pool $\mathcal P$ is the set of prompts covered by the next $N$ training steps.
Refreshing $\bar\pi$ once per pool keeps the readout aligned with the current policy, and holding it
fixed while the pool is scored follows the target-network construction in reinforcement learning
\citep{mnih2015human}. For each prompt $x_i\in\mathcal P$ we use $n$ responses sampled from the
reference model,
\begin{equation}
s_i
=
\operatorname{sd}_{v=1,\ldots,n}
\left[
\log
\frac{\bar\pi(y_v\mid x_i)}
{\pi_{\mathrm{ref}}(y_v\mid x_i)}
\right],
\qquad
y_v\sim\pi_{\mathrm{ref}}(\cdot\mid x_i).
\label{eq:readout}
\end{equation}
These responses and their reference log-probabilities are sampled and cached once before training,
and the estimates carry no gradient with respect to $\theta$ because $\bar\pi$ is fixed.
Under a prompt-specific exponential-tilt approximation,
$s_i/s_j\approx(\sigma_i/\sigma_j)(\tau_j/\tau_i)$; the practical
estimator therefore assumes approximately common effective scales
within each pool. These scales are distinct from the assigned loss
coefficients, and each pool is scored before its own updates.
Appendix~\ref{app:validation_of_scale_estimation} gives the approximation
analysis and two complementary validations.

Eq.~\ref{eq:readout} is subject to sampling variation at finite $n$. We shrink each estimate toward
the pool median,
\begin{equation}
\hat s_i
=
(1-\alpha)s_i
+
\alpha\operatorname{median}_{j\in\mathcal P}s_j,
\qquad
\alpha\in[0,1).
\label{eq:shrink}
\end{equation}
Eq.~\ref{eq:shrink} is an increasing affine map that fixes the pool median, and the median of
$\{\hat s_i\}_{i\in\mathcal P}$ therefore equals the median of $\{s_i\}_{i\in\mathcal P}$. The
coefficient at each prompt is
\begin{equation}
\beta_i
=
\beta_{\mathrm{anchor}}
\frac{\hat s_i}
{\operatorname{median}_{j\in\mathcal P}\hat s_j}
=
\beta_{\mathrm{anchor}}
\left[
(1-\alpha)
\frac{s_i}
{\operatorname{median}_{j\in\mathcal P}s_j}
+\alpha
\right].
\label{eq:rule}
\end{equation}
The medians in Eq.~\ref{eq:rule} are taken within the pool, and any factor common to the pool
therefore cancels. At $\alpha=0$ the coefficients follow the raw estimates. Increasing $\alpha$
contracts them toward $\beta_{\mathrm{anchor}}$ while the prompt at the pool median keeps
$\beta_{\mathrm{anchor}}$, and all coefficients converge to $\beta_{\mathrm{anchor}}$ as
$\alpha\to1$. A larger estimated reward standard deviation gives a larger coefficient and stronger
regularization toward the reference model.

KKT-DPO replaces the global coefficient $\beta$ in Eq.~\ref{eq:dpo-loss} with the per-prompt
coefficient $\beta_i$,
\begin{equation}
\mathcal L_{\mathrm{KKT\text{-}DPO}}(\theta)
=
-
\mathbb E_{
(x_i,y_w^{(i)},y_l^{(i)})
\sim\mathcal D_{\mathrm{pref}}
}
\Bigg[
\log\sigmoid\Bigg(
\beta_i
\Bigg[
\log
\frac{\pi_\theta(y_w^{(i)}\mid x_i)}
{\pi_{\mathrm{ref}}(y_w^{(i)}\mid x_i)}
-
\log
\frac{\pi_\theta(y_l^{(i)}\mid x_i)}
{\pi_{\mathrm{ref}}(y_l^{(i)}\mid x_i)}
\Bigg]
\Bigg)
\Bigg].
\label{eq:loss}
\end{equation}

Training begins with the learning-rate warmup of the standard DPO recipe,
which we adopt unchanged. All prompts share $\beta_{\mathrm{anchor}}$
during warmup, and Eq.~\ref{eq:loss} is then the vanilla DPO objective in
Eq.~\ref{eq:dpo-loss}. We take the first snapshot at the end of warmup.
The policy has moved away from the reference model by then, and every
prompt visited during warmup has been trained under the same
coefficient.
The per-prompt allocation begins with the first pool after warmup.
Algorithm~\ref{alg:kkt-dpo} summarizes the complete procedure.

\newcommand{\ci}[3]{\ensuremath{\text{#1}\mskip1mu
  {}^{\text{+#3}}_{\text{\textminus#2}}}}
\newcommand{\cib}[3]{\ensuremath{\textbf{#1}\mskip1mu
  {}^{\text{+#3}}_{\text{\textminus#2}}}}

\begin{table}[t]
\caption{Performance on open-ended evaluation. We report length-controlled (LC) and raw (WR) win
rates for AlpacaEval~v2.0, and style-controlled (SC) and raw (WR) win rates for Arena-Hard v0.1. Arena-Hard entries include bootstrap $95\%$ confidence intervals as offsets from the point estimate. The best score in each column is in \textbf{bold}.}

\label{tab:open-ended}
\centering
\small
\setlength{\tabcolsep}{4pt}
\renewcommand{\arraystretch}{1.05}
\begin{tabular*}{\textwidth}{@{\extracolsep{\fill}}l cccc cccc}
\toprule
\multirow{3}{*}{\textbf{Method}}
 & \multicolumn{4}{c}{\textbf{Mistral-Instruct-v0.2 (7B)}}
 & \multicolumn{4}{c}{\textbf{Llama-3-Instruct (8B)}} \\
\cmidrule(lr){2-5}\cmidrule(lr){6-9}
 & \multicolumn{2}{c}{\textbf{AlpacaEval~v2.0}} & \multicolumn{2}{c}{\textbf{Arena-Hard}}
 & \multicolumn{2}{c}{\textbf{AlpacaEval~v2.0}} & \multicolumn{2}{c}{\textbf{Arena-Hard}} \\
\cmidrule(lr){2-3}\cmidrule(lr){4-5}\cmidrule(lr){6-7}\cmidrule(lr){8-9}
 & \textbf{LC (\%)} & \textbf{WR (\%)} & \textbf{SC (\%)} & \textbf{WR (\%)}
 & \textbf{LC (\%)} & \textbf{WR (\%)} & \textbf{SC (\%)} & \textbf{WR (\%)} \\
\midrule
SFT & 23.65 & 19.38 & \ci{12.4}{1.2}{1.2} & \ci{10.3}{1.2}{1.1}
    & 30.19 & 30.67 & \ci{15.2}{1.3}{1.2} & \ci{18.4}{1.7}{1.5} \\
\midrule
DPO & 25.48 & 21.27 & \ci{13.7}{1.2}{1.4} & \ci{11.2}{1.1}{1.0}
    & 41.78 & 40.91 & \ci{24.8}{1.7}{2.1} & \ci{28.3}{1.9}{2.1} \\
IPO   & 25.88 & 20.76 & \ci{12.7}{1.2}{1.2} & \ci{10.6}{1.1}{1.1}
      & 34.72 & 35.57 & \ci{18.2}{1.2}{1.5} & \ci{20.9}{1.6}{1.5} \\
SimPO & 33.05 & 29.26 & \ci{17.1}{1.4}{1.4} & \ci{15.1}{1.3}{1.3}
      & 42.58 & 39.26 & \ci{19.5}{1.7}{1.5} & \ci{24.8}{1.7}{2.0}\\
\midrule
$\beta$-DPO & 32.16 & 31.97 & \ci{14.7}{1.3}{1.3} & \ci{14.3}{1.2}{1.3}
      & 41.52 & 38.57 & \ci{21.8}{1.4}{1.6} & \ci{25.4}{1.8}{1.7} \\
$\varepsilon$-DPO & 32.68 & 27.14 & \ci{15.6}{1.3}{1.2} & \ci{14.1}{1.3}{1.4}
      & 41.45 & 40.76 & \ci{24.5}{1.2}{1.6} & \ci{27.3}{1.5}{1.7} \\
MallowsPO-$\theta$ & 31.80 & 33.04 & \ci{14.3}{1.1}{1.2} & \ci{13.3}{1.3}{1.1}
      & 42.29 & 41.12 & \ci{25.5}{1.4}{1.9} & \ci{29.0}{1.9}{1.8} \\
\rowbg{gray!15}\textbf{KKT-DPO} & \textbf{34.17} & \textbf{34.49} & \cib{18.0}{1.3}{1.7} & \cib{18.9}{1.6}{1.5}
      & \textbf{44.65} & \textbf{43.91} & \cib{27.0}{1.9}{1.8} & \cib{30.3}{1.9}{1.8} \\
\bottomrule
\end{tabular*}
\end{table}

\section{Experiments}
\label{sec:exp}

We evaluate KKT-DPO by training Llama-3-8B-Instruct and Mistral-7B-Instruct-v0.2 in two settings. One targets open-ended benchmarks (Section~\ref{sec:exp-open-ended}), and the other targets reasoning, mathematics, coding, and instruction-following tasks (Section~\ref{sec:exp-reasoning}). In both settings, we use $n=5$ responses sampled from the reference model, $N=100$ training steps per pool, and a shrinkage weight of $\alpha=2/3$ by default. We reproduce all baselines and train KKT-DPO for one epoch on 8 AMD Instinct MI308X GPUs with 192\,GB of memory each. Detailed training settings and evaluation protocols are given in Appendix~\ref{app:training}. The cost of sampling and training is reported in Appendix~\ref{app:cost}.

\subsection{Open-ended benchmarks}
\label{sec:exp-open-ended}

\paragraph{Setup.} We train Llama-3-8B-Instruct on llama3-ultrafeedback and
Mistral-7B-Instruct-v0.2 on mistral-instruct-ultrafeedback, following SimPO
\citep{meng2024simpo}. We set $\beta=\beta_{\mathrm{anchor}}=0.01$. We evaluate on
AlpacaEval~v2.0 \citep{dubois2024length} and Arena-Hard~v0.1 \citep{li2024arenahard}, reporting the
length-controlled and raw win rates (LC, WR) of the former and the style-controlled and raw win
rates (SC, WR) of the latter. We compare KKT-DPO against SFT, DPO, IPO \citep{azar2024general},
SimPO \citep{meng2024simpo}, and the dynamic methods $\beta$-DPO \citep{wu2024betadpo},
$\varepsilon$-DPO \citep{lee2025epsilon}, and MallowsPO-$\theta$ \citep{qiu2025mallowspo}. Appendix~\ref{app:qwen-results} extends the evaluation to Qwen3.5-4B.

\paragraph{Results.} Table~\ref{tab:open-ended} reports the open-ended results. KKT-DPO attains the
best score on both models and on both benchmarks. The gains are consistent across both controlled and raw win rates. KKT-DPO gives the best LC and WR on AlpacaEval~v2.0 and the best SC and WR on Arena-Hard~v0.1 for both backbones. The effect is largest on Mistral, where KKT-DPO improves over
DPO by $8.69$ points of LC on AlpacaEval~v2.0 and $7.70$ points of WR on Arena-Hard~v0.1. Llama-3 also achieves the best performance on all benchmarks. These results show that per-prompt coefficients derived from the optimality conditions improve open-ended performance across models, supporting the effectiveness of the proposed KKT-DPO. We further report average response lengths and raw win rate standard errors for AlpacaEval~v2.0 in Appendix~\ref{app:results}. 

\begin{figure}[t]
    \centering
    \includegraphics[width=0.9\textwidth]
    {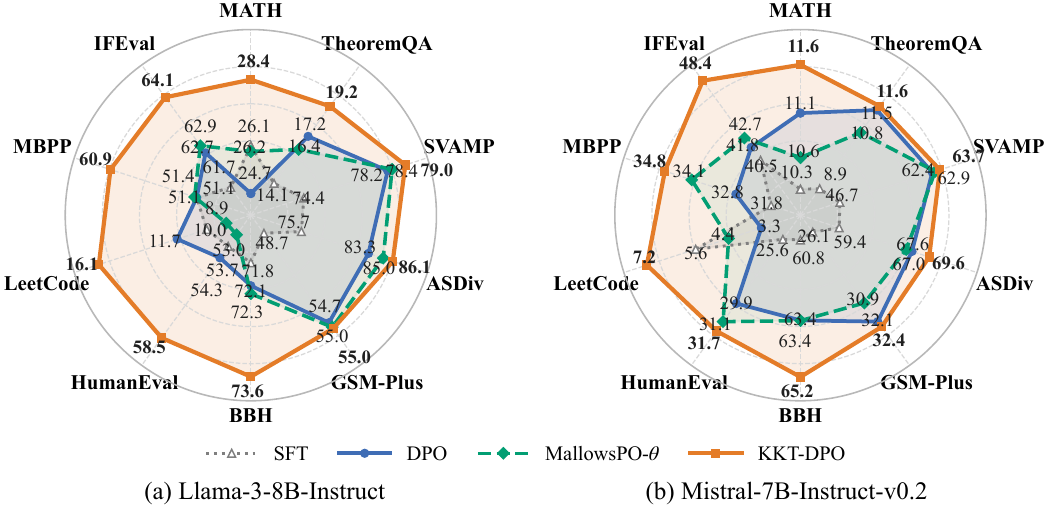}
    \caption{Reasoning, mathematics, coding, and instruction-following benchmark results. We report Exact Match for BBH, pass@1 for HumanEval and LeetCode, accuracy for MBPP, MATH, TheoremQA, SVAMP, ASDiv, and GSM-Plus. We report prompt-level strict accuracy for IFEval; full results are reported in Table~\ref{tab:ifeval}. The best scores are in \textbf{bold}.}
    \label{fig:downstream_results}
\end{figure}

\begin{table}[t]
\caption{Ablation study. \emph{Sample number $n=1$} makes the standard deviation
uninformative and recovers vanilla DPO.
\emph{Mis-specified sampling} sampled from the other LLM's reference model (Llama-3 $\leftrightarrow$ Mistral) instead of from its own. \emph{Mis-specified scoring} reads $\log\pi_{\mathrm{ref}}$ instead of the policy-to-reference
log-ratio. The best score in each column is in \textbf{bold}.}
\label{tab:ablations}
\centering
\small
\setlength{\tabcolsep}{3pt}
\renewcommand{\arraystretch}{1.05}
\begin{tabular*}{\textwidth}{@{\extracolsep{\fill}}l cccc cccc}
\toprule
\multirow{3}{*}{\textbf{Variant}}
 & \multicolumn{4}{c}{\textbf{Mistral-Instruct-v0.2 (7B)}}
 & \multicolumn{4}{c}{\textbf{Llama-3-Instruct (8B)}} \\
\cmidrule(lr){2-5}\cmidrule(lr){6-9}
 & \multicolumn{2}{c}{\textbf{AlpacaEval~v2.0}} & \multicolumn{2}{c}{\textbf{Arena-Hard}}
 & \multicolumn{2}{c}{\textbf{AlpacaEval~v2.0}} & \multicolumn{2}{c}{\textbf{Arena-Hard}} \\
\cmidrule(lr){2-3}\cmidrule(lr){4-5}\cmidrule(lr){6-7}\cmidrule(lr){8-9}
 & \textbf{LC (\%)} & \textbf{WR (\%)} & \textbf{SC (\%)} & \textbf{WR (\%)}
 & \textbf{LC (\%)} & \textbf{WR (\%)} & \textbf{SC (\%)} & \textbf{WR (\%)} \\
\midrule
SFT & 23.65 & 19.38 & \ci{12.4}{1.2}{1.2} & \ci{10.3}{1.2}{1.1}
    & 30.19 & 30.67 & \ci{15.2}{1.3}{1.2} & \ci{18.4}{1.7}{1.5} \\
\midrule
sample number $n=1$
    & 25.39 & 21.33 & \ci{13.6}{1.3}{1.4} & \ci{11.3}{1.1}{0.9}
    & 41.69 & 40.88 & \ci{24.6}{0.8}{1.1} & \ci{28.1}{1.1}{1.3} \\
mis-specified sampling
    & 32.77 & 30.56 & \ci{15.8}{1.2}{1.5} & \ci{14.4}{1.2}{1.4}
    & 41.19 & 40.35 & \ci{25.2}{1.1}{1.2} & \ci{28.7}{1.2}{1.2} \\
mis-specified scoring
    & 32.99 & 31.98 & \ci{16.2}{1.4}{1.4} & \ci{14.8}{1.2}{1.3}
    & 41.32 & 40.46 & \ci{25.5}{1.3}{1.2} & \ci{28.3}{1.3}{1.1} \\
\rowbg{gray!15}\textbf{KKT-DPO}
    & \textbf{34.17} & \textbf{34.49} & \cib{18.0}{1.3}{1.7} & \cib{18.9}{1.6}{1.5}
    & \textbf{44.65} & \textbf{43.91} & \cib{27.0}{1.9}{1.8} & \cib{30.3}{1.9}{1.8} \\
\bottomrule
\end{tabular*}
\end{table}

\subsection{Reasoning, mathematics, coding, and instruction-following tasks}
\label{sec:exp-reasoning}

\paragraph{Setup.} We train on the mixture of UltraFeedback and UltraInteract using the Eurus setup \citep{yuan2024eurus}, with $\beta=\beta_{\mathrm{anchor}}=0.1$. We evaluate on reasoning (BBH \citep{suzgun2023bbh}),
mathematics (MATH \citep{hendrycks2021math}, TheoremQA \citep{chen2023theoremqa}, SVAMP
\citep{patel2021svamp}, ASDiv \citep{miao2020asdiv}, GSM-Plus \citep{qiu2024gsmplus}), coding
(HumanEval \citep{chen2021codex}, LeetCode \citep{guo2024deepseekcoder}, MBPP
\citep{austin2021program}), and instruction-following (IFEval \citep{zhou2023ifeval}) tasks. We compare KKT-DPO against SFT and DPO.
We also evaluate MallowsPO-$\theta$ as a dynamic baseline.

\paragraph{Results.} Figure~\ref{fig:downstream_results} shows the results, with full numbers reported in Tables~\ref{tab:math-reasoning} and~\ref{tab:coding-instruction}. KKT-DPO outperforms DPO on all tasks for both
models, raising the average from $51.00$ to $54.11$ on Llama-3 and from $35.59$ to $37.64$ on
Mistral. KKT-DPO also outperforms MallowsPO-$\theta$ on every task for both backbones. On Llama-3 the gain averages $6.16$ points across the coding tasks and $1.92$ points across
the mathematics tasks, with the largest gain of $9.77$ points on MBPP. On Mistral the largest gain
is $6.66$ points on IFEval. Notably, DPO fails to improve on several tasks, falling below SFT on Llama-3's MATH and Mistral's LeetCode, keeping Llama-3's MBPP, and degrading the loose IFEval metrics on Llama-3 (Table~\ref{tab:ifeval}). In contrast, KKT-DPO improves MATH on Llama-3 to $28.38$, LeetCode on Mistral to $7.22$, and MBPP on Llama-3 to $60.90$, while also
improving the loose IFEval metrics. Since DPO and KKT-DPO share $\beta_{\mathrm{anchor}}$ and every
other training setting, these differences are attributable to the per-prompt coefficient allocation
in Eq.~\ref{eq:rule}. Across three matched training seeds, the highlighted Llama-3 MBPP
and Mistral IFEval P-strict gains average $9.52\pm1.89$ and
$6.59\pm0.83$ percentage points, respectively, with positive improvements
in every matched-seed comparison. Values are means $\pm$ sample standard
deviations; Table~\ref{tab:three-seed-validation} reports the results.

\subsection{Ablation study}
\label{sec:exp-ablation}

Table~\ref{tab:ablations} shows the results of ablating Eq.~\ref{eq:readout}. At $n=1$ the standard deviation is zero, so the implementation falls back to $\beta_{\mathrm{anchor}}$ for every prompt and the objective reduces to vanilla DPO, as stated in Section~\ref{sec:anchor}. Table~\ref{tab:ablations} shows that the result is close to the DPO result in
Table~\ref{tab:open-ended}. The remaining two variants each change one element of
Eq.~\ref{eq:readout} while keeping training and evaluation fixed. Mis-specified sampling scores responses sampled from the other LLM's reference model instead of from its own. Mis-specified scoring keeps the reference samples but reads $\log\pi_{\mathrm{ref}}$ instead of the
policy-to-reference log-ratio. Both substitutions lower every metric on both models, costing
$3.33$--$3.46$ points of AlpacaEval~v2.0 LC on Llama-3 and $1.18$--$1.40$ points on Mistral. These results support the design implied by Eq.~\ref{eq:sigma-s}, which is derived for responses drawn from the reference model and scored by the policy-to-reference log-ratio. We also report sensitivity analyses for the KKT-DPO hyperparameters of $\alpha$, $n$, $N$ and $\beta_\mathrm{anchor}$ in Appendix~\ref{app:sensitivity}.

\subsection{Shuffled-coefficient ablation}
\label{sec:exp-shuffle}

To test whether the coefficient distribution alone explains the gain,
we perform a within-pool shuffling experiment on Llama-3-8B-Instruct using
UltraFeedback. We record the coefficients from the original KKT-DPO run,
randomly permute them within each original pool, and reassign them to the
training examples. We then perform one additional training run with the
same per-example DPO objective. The shuffled run replays these
coefficients rather than re-estimating them from its own snapshots.
Common-coefficient warmup and all other training and evaluation settings
remain unchanged. This control preserves the coefficient mean and
distribution within each pool while changing the prompt-to-coefficient
assignment.

\begin{table}[t]
\caption{Shuffled coefficient ablation.
Shuffling preserves the original KKT-DPO coefficient distribution within each pool but changes its assignment to prompts. The best scores are in \textbf{bold}.}
\label{tab:coefficient-shuffling}
\centering
\small
\setlength{\tabcolsep}{7pt}
\begin{tabular}{lrrrr}
\toprule
& \multicolumn{2}{c}{AlpacaEval v2.0}
& \multicolumn{2}{c}{Arena-Hard} \\
\cmidrule(lr){2-3}\cmidrule(lr){4-5}
Method & LC (\%) & WR (\%) & SC (\%) & WR (\%) \\
\midrule
DPO
& 41.78 & 40.91 & 24.8 & 28.3 \\
KKT-DPO
& \textbf{44.65} & \textbf{43.91}
& \textbf{27.0} & \textbf{30.3} \\
Shuffled $\beta$
& 39.02 & 38.66 & 23.2 & 25.6 \\
\bottomrule
\end{tabular}
\end{table}

Table~\ref{tab:coefficient-shuffling} shows that shuffling lowers all
four scores below fixed-coefficient DPO. The mean KKT-DPO coefficient is 0.010509, 5.09\% above
DPO's fixed coefficient of 0.01. Shuffling preserves the original
coefficient mean and distribution exactly within each pool but
does not retain the gain. These results
support the importance of matching coefficients to prompts: preserving
the coefficient distribution alone is insufficient to retain the
improvement.

\subsection{Mechanism analysis}
\label{sec:exp-mechanism}

\begin{figure}
    \centering
    \includegraphics[width=\linewidth]{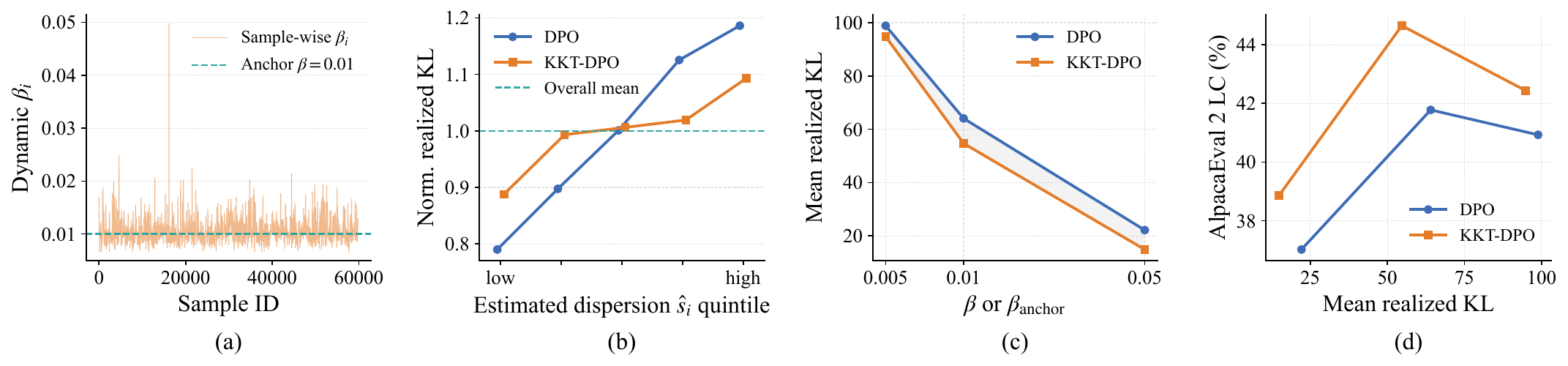}
    \caption{Per-prompt coefficients and realized divergence on Llama-3-8B-Instruct.
(a) Per-prompt $\beta_i$ against prompt index, with the anchor $\beta_{\mathrm{anchor}}=0.01$ marked.
(b) Realized KL by quintile of $\hat s_i$, normalized within each method by its own mean so that the panel shows relative allocation rather than overall level.
(c) Mean realized KL against $\beta$ for DPO and against $\beta_{\mathrm{anchor}}$ for KKT-DPO.
(d) AlpacaEval~v2.0 LC against mean realized KL over the same coefficient sweep as in (c).}
    \label{fig:mechanism-analysis}
\end{figure}

Figure~\ref{fig:mechanism-analysis} examines the mechanism of KKT-DPO on Llama-3-8B-Instruct.
Realized KL is the measured divergence of the trained policy from the reference model and is computed
as described in Appendix~\ref{app:divergence-measurement}. Figure~\ref{fig:mechanism-analysis}(a)
shows that $\beta_i$ spans roughly an order of magnitude around $\beta_{\mathrm{anchor}}=0.01$, with
most prompts near the anchor and a right tail reaching several times it. This is the skew that the
median in Eq.~\ref{eq:anchor} absorbs. Figure~\ref{fig:mechanism-analysis}(b) shows that under DPO
the normalized realized KL rises monotonically with $\hat s_i$, so prompts with a larger estimated
reward standard deviation absorb disproportionate divergence. Under KKT-DPO, the dependence of
realized KL on $\hat s_i$ is flatter, and the gap between the highest and lowest quintile narrows by
$48.1\%$. Figure~\ref{fig:mechanism-analysis}(c) shows that the anchor retains global control. Mean
realized KL falls monotonically as the coefficient increases for both methods and is lower for
KKT-DPO at every value. Figure~\ref{fig:mechanism-analysis}(d) shows that KKT-DPO attains higher
AlpacaEval~2 LC at lower realized KL over the same sweep. Together, these panels show that KKT-DPO
reallocates divergence across prompts while preserving overall control of the divergence level. At
matched coefficients, KKT-DPO gains up to $2.87$ LC points while reducing mean realized KL by
$4.1\%$ to $32.9\%$. These effects show that the gain comes from redistributing divergence rather
than from spending more of it.

\section{Conclusion}

In this paper, we study what determines the theoretically optimal coefficient $\beta$ for each prompt in DPO. We formulate preference alignment as a KL-constrained problem with the budget imposed separately at each prompt, introduce $\beta_i$ as the Lagrange multiplier of that constraint, and show that the KKT conditions determine the optimal multiplier uniquely. We further show that the optimal multiplier decomposes exactly as $\beta_i^\star=\sigma_i\Phi_i$, where the reward standard deviation under the reference model determines how the optimal multipliers differ across prompts and the dimensionless factor sets their overall level.
To turn this decomposition into a practical training rule, we propose \textbf{KKT-DPO}. KKT-DPO estimates the relative reward standard deviations from policy-to-reference log-ratios over reference-model samples scored under a lagged policy snapshot, and uses the coefficient already tuned for vanilla DPO as an anchor for the absolute level.
Experiments show that KKT-DPO attains the best score on AlpacaEval~v2.0 and Arena-Hard, and improves over DPO on reasoning, mathematics, coding, and instruction-following tasks. Ablation and mechanism analyses further indicate that these gains arise from the derived estimator and from reallocating divergence across prompts according to the optimality conditions, rather than from spending more divergence overall.
These results show that per-prompt coefficients derived from the optimality conditions provide an effective and principled way to improve direct preference optimization.

\subsection*{AI use statement}

We used generative AI tools to assist with translation, improve the readability and organization of the manuscript, and provide limited assistance with checking mathematical derivation steps and proof presentation. We did not use generative AI tools to generate data or conduct experiments. All AI-assisted text and derivations were reviewed and verified by the authors, and we take responsibility for the final content of this work, including all text, claims, proofs, and experimental results.

\bibliography{iclr2027_conference}
\bibliographystyle{iclr2027_conference}

\appendix
\numberwithin{figure}{section}
\numberwithin{table}{section}
\numberwithin{algorithm}{section}

\section{Related Work}
\label{sec:related}

\paragraph{Direct alignment algorithms.}
Reinforcement learning from human feedback fits a reward model to preferences and optimizes it
under a KL penalty, commonly with PPO
\citep{christiano2017deep,ziegler2019fine,stiennon2020learning,ouyang2022training,schulman2017ppo}.
DPO reparameterizes the optimum of the KL-regularized objective into a preference model and removes
explicit reward-model training and online rollouts \citep{rafailov2023dpo}. IPO replaces the
logistic loss with a squared loss \citep{azar2024general}, whereas SimPO uses a reference-free
implicit reward and a fixed target margin \citep{meng2024simpo}. These methods use one global
objective coefficient across the training corpus.

\paragraph{Dynamic coefficients in preference optimization.}
Several methods vary an objective coefficient across batches or examples. $\beta$-DPO compares the
batch mean implicit-reward margin with a moving baseline, assigns one coefficient to the batch, and
filters examples using the same margin \citep{wu2024betadpo}. $\varepsilon$-DPO selects among
$\beta/(1+\varepsilon)$, $\beta$, and $\beta/(1-\varepsilon)$ for each preference pair according to a
local perturbation criterion \citep{lee2025epsilon}. MallowsPO assigns a prompt-dependent factor
derived from a Mallows ranking model and estimates it using reference-model uncertainty
\citep{qiu2025mallowspo}. Alpha-DPO adapts the reward margin rather than the coefficient
\citep{wu2025alphadpo}, and decoding-time realignment varies the coefficient at inference rather
than during training \citep{liu2024decoding}. Among methods that vary the training-time coefficient, the signal is method-specific: for example, a batch statistic, a local perturbation test, or a ranking-model assumption.
We instead ask which allocation follows from the constraint itself.
Section~\ref{sec:kkt} identifies this family of objectives as the Lagrangian of the KL constraint
imposed separately at each prompt, so its coefficients are the dual variables of those constraints;
Proposition~\ref{prop:char} selects the member of the family whose constraint is active at every
prompt, and Proposition~\ref{prop:decomp} shows that this member decomposes into the reward standard deviation under the reference model and a dimensionless factor determined by the standardized reward distribution and the budget.

\paragraph{KL-constrained policy optimization.}
The exponentially tilted policy in Eq.~\ref{eq:rlhf-tilted} is the solution of KL-regularized policy
improvement and appears in reward-weighted regression, advantage-weighted regression, REPS, and MPO
\citep{peters2007rwr,peng2019awr,peters2010reps,abdolmaleki2018mpo}. The same objective can also be
interpreted as distribution matching \citep{korbak2022reinforcement}. REPS and MPO already obtain the
multiplier from the constraint rather than fixing it in advance, but the constraint they impose is a
divergence averaged over states and therefore yields one multiplier for the aggregate constraint;
Section~\ref{sec:kkt} imposes the constraint at each prompt and obtains one multiplier per prompt.
Temporal adaptations are complementary: RLHF can update a global penalty to track a target
divergence \citep{ziegler2019fine}, while TR-DPO periodically changes the reference model
\citep{gorbatovski2024trdpo}. Because quality need not vary monotonically with realized divergence
\citep{gao2023scaling,rafailov2024scaling}, Section~\ref{sec:exp-mechanism} reports quality against the
realized divergence rather than at a single coefficient.

\paragraph{Reward standardization.}
GRPO standardizes rewards or advantages within a group of responses to the same prompt
\citep{shao2024deepseekmath}, and subsequent work studies the optimization consequences of that
normalization \citep{liu2025drgrpo}. The quantity it forms is the standardized reward $\tilde r_i$ of
Section~\ref{sec:homogeneity}. Proposition~\ref{prop:decomp} assigns that standardization a further role:
scaling the reward by its dispersion and scaling the coefficient by its dispersion are two sides of
one identity. GRPO acts on the reward side, whereas Section~\ref{sec:anchor} acts on the coefficient side and therefore preserves the DPO functional form while changing its per-prompt coefficient.

\section{Proofs and Modeling Details for Section~\ref{sec:theory}}
\label{app:proofs}

\subsection{Proof of Lemma~\ref{lem:mono}}
\label{app:mono}

Throughout this section, the response space $\mathcal Y$ is finite, $\pi_{\mathrm{ref}}(\cdot\mid x)$ has full support, and $r(x,\cdot)$ is nonconstant. Fix a prompt $x$ and suppress it from the notation. Let
\begin{equation}
q(y)=\pi_{\mathrm{ref}}(y\mid x),
\qquad
r(y)=r(x,y).
\label{eq:app-abbreviations}
\end{equation}
For $t\geq 0$, define the cumulant-generating function
\begin{equation}
\Psi(t)
=
\log
\mathbb E_{y\sim q}
\left[e^{t r(y)}\right]
=
\log
\sum_{y\in\mathcal Y}q(y)e^{t r(y)}.
\label{eq:app-cgf}
\end{equation}
and define the exponentially tilted distribution
\begin{equation}
p_t(y)
=
q(y)\exp\left(t r(y)-\Psi(t)\right).
\label{eq:app-tilt}
\end{equation}
The policy in Eq.~\ref{eq:rlhf-tilted} is $p_t$ with $t=1/\beta$.

Let
\begin{equation}
r^\star=\max_{y\in\mathcal Y}r(y),
\qquad
\mathcal Y^\star=\{y\in\mathcal Y:r(y)=r^\star\},
\qquad
Q^\star=q(\mathcal Y^\star),
\label{eq:app-max-set}
\end{equation}
and define
\begin{equation}
K_{\max}(x)=-\log Q^\star.
\label{eq:app-kmax}
\end{equation}

\begin{lemma}
Fix a prompt $x$, adopt the assumptions of Section~\ref{sec:kkt}, and let $K_{\max}(x)$ be as
defined there.
\begin{enumerate}
\item[(i)] $D_{\mathrm{KL}}(\pi_\beta(\cdot\mid x)\,\|\,\pi_{\mathrm{ref}}(\cdot\mid x))$ depends on
the reward only through the distribution of $r(x,y)$ induced by $y\sim\pi_{\mathrm{ref}}(\cdot\mid x)$;
\item[(ii)] the divergence is continuous and strictly decreasing in $\beta\in(0,\infty)$, with
limits $K_{\max}(x)$ as $\beta\to0^+$ and $0$ as $\beta\to\infty$, and it is therefore a bijection
from $(0,\infty)$ onto $(0,K_{\max}(x))$;
\item[(iii)] $0<K_{\max}(x)<\infty$, where positivity follows from the nonconstancy of $r(x,\cdot)$
and finiteness from the full support of $\pi_{\mathrm{ref}}(\cdot\mid x)$.
\end{enumerate}
\end{lemma}

\begin{proof}
Because $\mathcal Y$ is finite, $\Psi$ is differentiable to every order. Differentiating Eq.~\ref{eq:app-cgf} gives
\begin{equation}
\Psi'(t)=\mathbb E_{p_t}[r],
\qquad
\Psi''(t)=\operatorname{Var}_{p_t}[r].
\label{eq:app-cgf-derivatives}
\end{equation}
Since $q$ has full support, so does $p_t$ for every finite $t$. The reward is nonconstant on this support, and therefore
\begin{equation}
\Psi''(t)=\operatorname{Var}_{p_t}[r]>0.
\label{eq:app-positive-variance}
\end{equation}

Equation~\ref{eq:app-tilt} gives
\begin{equation}
\log\frac{p_t(y)}{q(y)}
=
t r(y)-\Psi(t).
\label{eq:app-log-density-ratio}
\end{equation}
Taking the expectation under $p_t$ yields
\begin{equation}
D_{\mathrm{KL}}(p_t\|q)
=
t\Psi'(t)-\Psi(t).
\label{eq:app-kl-cgf}
\end{equation}
Thus the divergence depends on $r$ only through the distribution of $r(y)$ under $y\sim q$, equivalently through its cumulant-generating function $\Psi$, proving part~(i).

Differentiating Eq.~\ref{eq:app-kl-cgf} with respect to $t$ gives
\begin{equation}
\frac{\mathrm d}{\mathrm dt}
D_{\mathrm{KL}}(p_t\|q)
=
t\Psi''(t)
=
t\operatorname{Var}_{p_t}[r]
>0
\qquad (t>0).
\label{eq:app-kl-derivative-t}
\end{equation}
Using $t=1/\beta$ and the chain rule,
\begin{equation}
\frac{\mathrm d}{\mathrm d\beta}
D_{\mathrm{KL}}(\pi_\beta\|q)
=
-\frac{\operatorname{Var}_{\pi_\beta}[r]}{\beta^3}
<0.
\label{eq:app-kl-derivative-beta}
\end{equation}
This proves strict monotonicity in the multiplier.

As $\beta\to\infty$, $t\to0$ and $p_t\to q$. Because $\Psi(0)=0$, Eq.~\ref{eq:app-kl-cgf} gives
\begin{equation}
\lim_{\beta\to\infty}
D_{\mathrm{KL}}(\pi_\beta\|q)=0.
\label{eq:app-limit-infinity}
\end{equation}
For the other limit, Eq.~\ref{eq:app-tilt} can be written as
\begin{equation}
p_t(y)
=
\frac{
q(y)e^{-t(r^\star-r(y))}
}{
Q^\star+
\sum_{z\notin\mathcal Y^\star}
q(z)e^{-t(r^\star-r(z))}
}.
\label{eq:app-low-temperature-form}
\end{equation}
Every $z\notin\mathcal Y^\star$ has a strictly positive reward gap. Hence, as $t\to\infty$,
\begin{equation}
p_t(y)
\longrightarrow
q^\star(y)
=
\begin{cases}
q(y)/Q^\star, & y\in\mathcal Y^\star,\\
0, & y\notin\mathcal Y^\star.
\end{cases}
\label{eq:app-restricted-reference}
\end{equation}
Since $\mathcal Y$ is finite and $p_t(y)\to q^\star(y)$ for every $y$, the KL sum converges termwise, with the convention $0\log 0=0$. Therefore
\begin{equation}
\lim_{\beta\to0^+}
D_{\mathrm{KL}}(\pi_\beta\|q)
=
D_{\mathrm{KL}}(q^\star\|q)
=
-\log Q^\star
=
K_{\max}(x).
\label{eq:app-limit-zero}
\end{equation}
Together with Eq.~\ref{eq:app-kl-derivative-beta}, these limits prove part~(ii).

A policy $p$ maximizes expected reward if and only if it is supported on $\mathcal Y^\star$. For every such policy,
\begin{equation}
\begin{aligned}
D_{\mathrm{KL}}(p\|q)
&=
\sum_{y\in\mathcal Y^\star}
p(y)\log\frac{p(y)}{q(y)}\\
&=
D_{\mathrm{KL}}(p\|q^\star)-\log Q^\star\\
&\geq
-\log Q^\star
=
K_{\max}(x),
\end{aligned}
\label{eq:app-kmax-minimality}
\end{equation}
with equality if and only if $p=q^\star$. Nonconstancy of the reward and full support of $q$ imply $\mathcal Y^\star\subsetneq\mathcal Y$, so $Q^\star<1$ and $K_{\max}(x)>0$. This proves part~(iii).
\end{proof}

\subsection{Proof of Proposition~\ref{prop:char}}
\label{app:propchar}

\begin{proof}
Fix $x_i$, abbreviate $q(y)=\pi_{\mathrm{ref}}(y\mid x_i)$ and $r(y)=r(x_i,y)$, and suppose that $0<K<K_{\max}(x_i)$. Lemma~\ref{lem:mono} gives a unique $\widehat\beta>0$ satisfying
\begin{equation}
D_{\mathrm{KL}}
\left(
\pi_{\widehat\beta}(\cdot\mid x_i)
\,\middle\|\,
\pi_{\mathrm{ref}}(\cdot\mid x_i)
\right)
=K.
\label{eq:app-unique-root}
\end{equation}
Let
\begin{equation}
\widehat p(y)
=
\frac{q(y)e^{r(y)/\widehat\beta}}
{Z_{\widehat\beta}(x_i)}.
\label{eq:app-optimal-tilt}
\end{equation}
The policy $\widehat p$ is strictly positive and normalized. Stationarity of the Lagrangian in Eq.~\ref{eq:lagrangian} requires
\begin{equation}
r(y)
-
\widehat\beta
\left(
\log\frac{\widehat p(y)}{q(y)}+1
\right)
-
\widehat\lambda
=0.
\label{eq:app-stationarity}
\end{equation}
Because
\begin{equation}
\log\frac{\widehat p(y)}{q(y)}
=
\frac{r(y)}{\widehat\beta}
-
\log Z_{\widehat\beta}(x_i),
\label{eq:app-stationarity-substitution}
\end{equation}
Eq.~\ref{eq:app-stationarity} holds with
\begin{equation}
\widehat\lambda
=
\widehat\beta
\left(
\log Z_{\widehat\beta}(x_i)-1
\right).
\label{eq:app-normalization-multiplier}
\end{equation}
Equation~\ref{eq:app-unique-root} gives primal feasibility and activity of the KL constraint; $\widehat\beta>0$ gives dual feasibility; and
\begin{equation}
\widehat\beta
\left[
D_{\mathrm{KL}}(\widehat p\|q)-K
\right]
=0
\label{eq:app-complementary-slackness}
\end{equation}
gives complementary slackness.

The sufficiency of these conditions follows directly from the Gibbs identity. For any policy $p$ on $\mathcal Y$,
\begin{equation}
\begin{aligned}
&\mathbb E_p[r]
-
\widehat\beta
\left[
D_{\mathrm{KL}}(p\|q)-K
\right]\\
&\qquad=
\widehat\beta
\left[
K+\log Z_{\widehat\beta}(x_i)
\right]
-
\widehat\beta
D_{\mathrm{KL}}(p\|\widehat p).
\end{aligned}
\label{eq:app-gibbs-identity}
\end{equation}
Thus $\widehat p$ uniquely maximizes the Lagrangian over the probability simplex. For every feasible $p$,
\begin{equation}
\begin{aligned}
\mathbb E_{\widehat p}[r]
&=
\mathcal L_i(\widehat p,\widehat\beta,\widehat\lambda)\\
&\geq
\mathcal L_i(p,\widehat\beta,\widehat\lambda)\\
&=
\mathbb E_p[r]
+
\widehat\beta
\left[
K-D_{\mathrm{KL}}(p\|q)
\right]\\
&\geq
\mathbb E_p[r].
\end{aligned}
\label{eq:app-kkt-sufficiency}
\end{equation}
Therefore $\widehat p$ solves Eq.~\ref{eq:per-prompt-kl-constraint}.

It remains to establish uniqueness of the multiplier. The dual function for $\beta>0$ is
\begin{equation}
g(\beta)
=
\sup_p
\left\{
\mathbb E_p[r]
-
\beta
\left[
D_{\mathrm{KL}}(p\|q)-K
\right]
\right\}
=
\beta K+\beta\Psi\left(\frac{1}{\beta}\right).
\label{eq:app-dual}
\end{equation}
Differentiating and using Eq.~\ref{eq:app-kl-cgf} yields
\begin{equation}
g'(\beta)
=
K-D_{\mathrm{KL}}(\pi_\beta\|q),
\qquad
g''(\beta)
=
\frac{\operatorname{Var}_{\pi_\beta}[r]}{\beta^3}
>0.
\label{eq:app-dual-derivatives}
\end{equation}
Hence $g$ is strictly convex. Lemma~\ref{lem:mono} gives
\begin{equation}
\lim_{\beta\to0^+}g'(\beta)
=
K-K_{\max}(x_i)<0,
\qquad
\lim_{\beta\to\infty}g'(\beta)
=
K>0.
\label{eq:app-dual-derivative-limits}
\end{equation}
The unique minimizer is therefore the unique root in Eq.~\ref{eq:app-unique-root}. A zero multiplier cannot be optimal because it selects a reward-maximizing policy, and every such policy has divergence at least $K_{\max}(x_i)>K$.

Finally, the reference model is strictly feasible because its divergence is zero. Slater's condition therefore guarantees KKT necessity and strong duality. Consequently, $\beta_i^\star=\widehat\beta$, and the optimal policy is $\pi_{\beta_i^\star}(\cdot\mid x_i)$.
\end{proof}

\subsection{Proof of Proposition~\ref{prop:decomp}}

\begin{proof}
Fix the reference model and budget, and write $\beta^\star[r]$ for the unique multiplier characterized by Proposition~\ref{prop:char}. For any $c\in\mathbb R$, $a>0$, and $\beta>0$, exponential tilting gives
\begin{equation}
\pi_{\beta}^{\,r+c}
=
\pi_{\beta}^{\,r},
\qquad
\pi_{a\beta}^{\,ar}
=
\pi_{\beta}^{\,r},
\label{eq:app-policy-invariances}
\end{equation}
because response-independent factors cancel from the normalizer. Translation and positive rescaling also leave the reward-maximizing set, and therefore $K_{\max}$, unchanged. Uniqueness in Proposition~\ref{prop:char} implies
\begin{equation}
\beta^\star[r+c]
=
\beta^\star[r],
\qquad
\beta^\star[ar]
=
a\beta^\star[r].
\label{eq:app-homogeneity}
\end{equation}
For prompt $x_i$, full support and reward nonconstancy imply $\sigma_i>0$, and
\begin{equation}
r(x_i,\cdot)
=
\mu_i+\sigma_i\tilde r_i.
\label{eq:app-standardized-decomposition}
\end{equation}
Applying Eq.~\ref{eq:app-homogeneity} first to the translation and then to the positive rescaling gives
\begin{equation}
\beta_i^\star
=
\beta^\star[\mu_i+\sigma_i\tilde r_i]
=
\sigma_i\beta^\star[\tilde r_i]
=
\sigma_i\Phi_i.
\label{eq:app-multiplier-decomposition}
\end{equation}
Thus $\Phi_i$ depends only on the standardized reward distribution and the budget.
\end{proof}

\subsection{Proof of Corollary~\ref{cor:ratio}}

\begin{proof}
If $x_i$ and $x_j$ have the same standardized reward distribution under their respective reference
policies, then the cumulant-generating functions of their standardized rewards coincide. By
Lemma~\ref{lem:mono}(i), their KL-divergence curves coincide as functions of the multiplier. Taking
the limit as $\beta\to0^+$ and applying Lemma~\ref{lem:mono}(ii) gives
\begin{equation}
K_{\max}(x_i)=K_{\max}(x_j).
\label{eq:app-kmax-equal}
\end{equation}
For any shared budget $0<K<K_{\max}(x_i)$, uniqueness in Proposition~\ref{prop:char} therefore gives
$\Phi_i=\Phi_j$. Proposition~\ref{prop:decomp} then yields
\begin{equation}
\frac{\beta_i^\star}{\beta_j^\star}
=
\frac{\sigma_i\Phi_i}{\sigma_j\Phi_j}
=
\frac{\sigma_i}{\sigma_j}.
\label{eq:app-ratio-proof}
\end{equation}
\end{proof}

\subsection{Comparison of KL Budget Formulations}
\label{app:comparison_of_KL_budget_formulations}
Eq.~\ref{eq:global-kl-constraint} constrains average divergence, allowing prompts with smaller KL to compensate for prompts with larger KL. This allocation is appropriate when the objective is to maximize expected reward under an overall budget. Eq.~\ref{eq:per-prompt-kl-constraint} instead provides an independent divergence bound at each prompt. When $\overline{K}=K$, its feasible set is contained in that of Eq.~\ref{eq:global-kl-constraint}, so its optimal expected reward cannot exceed the average-constrained optimum.

Heterogeneous per-prompt budgets express different divergence tolerances and require a justified allocation of those tolerances. KL measures departure from each prompt's reference distribution; differences in response determinism or diversity alone do not specify the appropriate upper bounds. We therefore use a common budget as a task-agnostic default when task-specific tolerances are unspecified. The same budget still permits different reference distributions, reward scales, optimal policies, and multipliers.

This comparison concerns exact constrained optima. The multiplier of Eq.~\ref{eq:global-kl-constraint} is calibrated to its specified budget, whereas standard DPO uses a preset coefficient. The feasible-set relationship therefore does not by itself order the performance of the implemented methods. Likewise, median-anchored KKT-DPO does not explicitly enforce Eq.~\ref{eq:per-prompt-kl-constraint}. Designing and evaluating heterogeneous budgets based on specified task requirements remains a direction for further research.

\section{Training and Evaluation Details}
\label{app:training}

\subsection{Models, training data, and training configurations}

We use Llama-3-8B-Instruct\footnote{https://huggingface.co/meta-llama/Meta-Llama-3-8B-Instruct} and Mistral-7B-Instruct-v0.2\footnote{https://huggingface.co/mistralai/Mistral-7B-Instruct-v0.2} in all main LLM experiments.
All methods are trained for one epoch with an effective batch size of 128, and we select the last checkpoint rather than a validation-selected best checkpoint.

Open-ended experiments follow the SimPO training setup and use the corresponding on-policy UltraFeedback datasets released with SimPO \citep{meng2024simpo}: \texttt{princeton-nlp/llama3-ultrafeedback}\footnote{https://huggingface.co/datasets/princeton-nlp/llama3-ultrafeedback} and \texttt{princeton-nlp/mistral-instruct-ultrafeedback}\footnote{https://huggingface.co/datasets/princeton-nlp/mistral-instruct-ultrafeedback}. Each prompt already includes five responses together with the preferred and rejected response selected by the released dataset. The dataset construction uses PairRM to choose the highest- and lowest-scoring responses \citep{jiang2023llmblender}; we use the released pairs directly and do not rerun PairRM.

Reasoning, mathematics, coding, and instruction-following experiments follow the training data construction used in \citet{yuan2024eurus}, \emph{Advancing LLM Reasoning Generalists with Preference Trees}. Concretely, we follow the Eurus repository and train on the mixture of \texttt{UltraInteract\_pair}\footnote{https://huggingface.co/datasets/openbmb/UltraInteract\_pair} and UltraFeedback. The resulting corpus contains approximately 275K preference pairs in a 79:21 ratio. Examples exceeding the maximum sequence length are filtered rather than truncated. 

For all baselines, we follow the released implementations as closely as possible. The open-ended training configuration, including learning rates, follows the SimPO codebase\footnote{https://github.com/princeton-nlp/SimPO}. For the dynamic baselines, we use the released implementations of $\beta$-DPO from \footnote{https://github.com/junkangwu/beta-DPO}; $\varepsilon$-DPO from \footnote{https://github.com/oddqueue/e-dpo}; and MallowsPO from \footnote{https://github.com/haoxian-chen/MallowsPO}. IPO uses the native \texttt{DPOTrainer} in Hugging Face TRL 0.13.0 with \texttt{loss\_type="ipo"}. In this implementation, the loss includes per-token normalization, which follows TRL and is not part of the original IPO objective. For MallowsPO, we report only the MallowsPO-$\theta$ variant implemented in the released repository; the unimplemented MallowsPO-$\phi$ branch is not included in our comparison.

For the reasoning, mathematics, coding, and instruction-following
setting, we compare against SFT and DPO, and additionally evaluate
MallowsPO-$\theta$. Extending the comparison to other dynamic $\beta$
baselines would require method-specific retuning on the substantially
larger 275K-pair, 4096-token training setup.
In particular, \texttt{UltraInteract\_pair} contains multi-turn
conversations, and directly transferring open-ended settings would not
provide a reliable comparison. When equal and sufficient tuning budgets
cannot be provided for all methods, reporting untuned downstream results
would introduce a systematic unfairness. We therefore restrict the
comparison to baselines for which we can ensure a reliable and matched
training protocol.
For MallowsPO-$\theta$, we follow \citet{qiu2025mallowspo} and
recalibrate its dispersion parameter $\phi^\star$ on the training split
of the mixed dataset so that the empirical mean of $c(x)$ is one.
The remaining training settings are reported in
Table~\ref{tab:objective-training-config}.

Table~\ref{tab:open-ended-training-config} and Table~\ref{tab:objective-training-config} summarize the training configurations.

\begin{table}[t]
\caption{Open-ended training configurations.}
\label{tab:open-ended-training-config}
\centering
\small
\setlength{\tabcolsep}{7pt}
\begin{tabular}{@{}lcc@{}}
\toprule
Configuration & Mistral-Instruct-v0.2 & Llama-3-Instruct \\
\midrule
Model & Mistral-7B-Instruct-v0.2 & Llama-3-8B-Instruct \\
Training data & On-policy UltraFeedback & On-policy UltraFeedback \\
$\beta_{\mathrm{anchor}}$ & 0.01 & 0.01 \\
Maximum sequence length & 2048 & 2048 \\
Overlength handling & Filter & Filter \\
Epochs & 1 & 1 \\
Effective batch size & 128 & 128 \\
Learning rate & $5\times10^{-7}$ & $7\times10^{-7}$ \\
Checkpoint & Last & Last \\
KKT-DPO defaults & \multicolumn{2}{c}{$n=5$, $N=100$ steps, $\alpha=2/3$} \\
Hardware & \multicolumn{2}{c}{8 AMD Instinct MI308X GPUs (192\,GB each)} \\
\bottomrule
\end{tabular}
\end{table}

\begin{table}[t]
\caption{Training configurations for reasoning, mathematics, coding, and instruction-following tasks.}
\label{tab:objective-training-config}
\centering
\small
\setlength{\tabcolsep}{7pt}
\begin{tabular}{@{}lcc@{}}
\toprule
Configuration & Mistral-Instruct-v0.2 & Llama-3-Instruct \\
\midrule
Model & Mistral-7B-Instruct-v0.2 & Llama-3-8B-Instruct \\
Training data & \multicolumn{2}{c}{\texttt{UltraInteract\_pair} + UltraFeedback} \\
$\beta_{\mathrm{anchor}}$ & 0.1 & 0.1 \\
Maximum sequence length & 4096 & 4096 \\
Overlength handling & Filter & Filter \\
Epochs & 1 & 1 \\
Effective batch size & 128 & 128 \\
Learning rate & $5\times10^{-7}$ & $7\times10^{-7}$ \\
Checkpoint & Last & Last \\
KKT-DPO defaults & \multicolumn{2}{c}{$n=5$, $N=100$ steps, $\alpha=2/3$} \\
Hardware & \multicolumn{2}{c}{8 AMD Instinct MI308X GPUs (192\,GB each)} \\
\bottomrule
\end{tabular}
\end{table}

\subsection{KKT-DPO implementation}
\label{app:kkt-implementation}

The reference model is frozen throughout training. For each training prompt $x_i$, we draw $n=5$ responses from the reference model and cache their response tokens together with the corresponding reference log probabilities. Every $N=100$ optimizer steps, a lagged policy snapshot $\bar\pi$ scores the cached responses needed by the next training window without gradients. For prompt $x_i$, the implementation computes
\begin{equation}
s_i
=
\operatorname{sd}_{v=1,\ldots,n}
\left[
\log\bar\pi(y_v\mid x_i)
-
\log\pi_{\mathrm{ref}}(y_v\mid x_i)
\right],
\label{eq:app-readout}
\end{equation}
where $y_v\sim\pi_{\mathrm{ref}}(\cdot\mid x_i)$. This is the implementation form of Eq.~\ref{eq:readout}.

Let $m$ be the median of $s_i$ within the current pool. The shrunk estimate and coefficient are
\begin{equation}
\hat s_i
=
(1-\alpha)s_i+\alpha m,
\qquad
\beta_i
=
\beta_{\mathrm{anchor}}
\frac{\hat s_i}{m},
\label{eq:app-practical-coefficient}
\end{equation}
with $\alpha=2/3$. Because this shrinkage is an increasing affine map that fixes the pool median, Eq.~\ref{eq:app-practical-coefficient} is equivalent to Eq.~\ref{eq:rule}. As described in Section~\ref{sec:rule}, training begins with the standard DPO warmup under the anchor $\beta_{\mathrm{anchor}}$, and the first lagged snapshot $\bar\pi$ is taken at the end of warmup. The first pool after warmup is therefore scored with that warmup-completed snapshot rather than with a static fallback. Only a pool whose median is undefined, zero, or non-finite falls back to the static anchor. During each gradient update, $\beta_i$ is treated as detached, so the backward pass is exactly the standard DPO backward pass with a per-example coefficient lookup.

For a fixed cache of $\hat s_i$ values and a fixed pool median $m$, changing $\beta_{\mathrm{anchor}}$ scales all implementation coefficients uniformly. Consequently, $\beta_i/\beta_{\mathrm{anchor}}$ and the coefficient ranking are invariant to the anchor scale. This is an analytic property of Eq.~\ref{eq:app-practical-coefficient} rather than a separate empirical claim.

Additional hyperparameter sensitivity analyses, including variations of the KKT-DPO implementation choices, are reported in Section~\ref{app:sensitivity}.

\subsection{Evaluation protocols}

\paragraph{Open-ended evaluation.}
AlpacaEval~v2.0 uses the official evaluation code and default configuration \footnote{https://github.com/tatsu-lab/alpaca\_eval} and reports length-controlled win rate (LC) and raw win rate (WR) over 805 prompts \citep{dubois2024length}. We use \texttt{gpt-4o} as the judge model for all methods.

Arena-Hard v0.1 uses the official evaluation code and default configuration \footnote{https://github.com/lmarena/arena-hard-auto} on 500 prompts and reports style-controlled win rate (SC) and raw win rate (WR) \citep{li2024arenahard}. We use \texttt{gpt-4.1} as the judge model for all methods.

Because our AlpacaEval and Arena-Hard runs use judge models that differ from some public leaderboard settings, the absolute numbers are not expected to match those leaderboards exactly. All methods in our comparison, however, are evaluated under the same judge model within each benchmark.

\paragraph{Reasoning, mathematics, coding, and instruction-following tasks evaluation.}
These benchmarks use the unmodified default evaluation pipeline released with \citet{yuan2024eurus}, \emph{Advancing LLM Reasoning Generalists with Preference Trees} \footnote{https://github.com/OpenBMB/Eurus}. Both generation and benchmark-specific scoring follow that repository directly. Table~\ref{tab:benchmark-settings} reports the evaluation set sizes, metrics, and decoding settings.

\begin{table}[t]
\caption{Reasoning, mathematics, coding, and instruction-following tasks evaluation settings. Each entry uses one generated response per prompt.}
\label{tab:benchmark-settings}
\centering
\small
\setlength{\tabcolsep}{4pt}
\begin{tabular}{@{}p{0.17\textwidth}p{0.16\textwidth}r p{0.19\textwidth}p{0.28\textwidth}@{}}
\toprule
Category & Benchmark & Examples & Metric & Decoding \\
\midrule
Mathematics & MATH & 5,000 & Accuracy & Greedy, max 1,024 \\
& TheoremQA & 800 & Accuracy & Greedy, max 1,024 \\
& SVAMP & 1,000 & Accuracy & Greedy, max 1,024 \\
& ASDiv & 618 & Accuracy & Greedy, max 1,024 \\
& GSM-Plus & 10,552 & Accuracy & Greedy, max 1,024 \\
Coding & HumanEval & 164 & pass@1 & Temperature 0.2, max 1,024 \\
& LeetCode & 180 & pass@1 & Greedy, max 1,024 \\
& MBPP & 399 & Execution accuracy & Greedy, max 512 \\
Reasoning & BBH (CoT) & 6,511 & Exact match & Greedy, max 2,048 \\
instruction-following & IFEval & 541 prompts & Strict/loose & Temperature 0.7, max 1,024 \\
\bottomrule
\end{tabular}
\end{table}

IFEval contains 541 prompts and 834 verifiable instructions \citep{zhou2023ifeval}. Prompt-level evaluation requires every instruction in a prompt to pass, whereas instruction-level evaluation scores each instruction independently. Strict scoring evaluates the original response, and loose scoring evaluates the standardized response transformations defined by the official implementation. Generation uses the model chat template without an added system prompt.

\subsection{Algorithm}

Algorithm~\ref{alg:kkt-dpo} gives the full training procedure corresponding to the implementation described above and to the objective in Eq.~\ref{eq:loss}.

\begin{algorithm}[t]
\caption{KKT-DPO}
\label{alg:kkt-dpo}
\begin{algorithmic}[1]
\Require preference data $\{(x_i,y_w^{(i)},y_l^{(i)})\}$, reference model $\pi_{\mathrm{ref}}$, anchor $\beta_{\mathrm{anchor}}$, warmup steps $W$, steps per pool $N$, reference sample count $n$, shrinkage weight $\alpha$, learning rate $\eta$
\State Draw $y_1,\ldots,y_n\sim\pi_{\mathrm{ref}}(\cdot\mid x_i)$ for each prompt $x_i$ and cache $\log\pi_{\mathrm{ref}}(y_v\mid x_i)$
\State Initialize $\theta$ from $\pi_{\mathrm{ref}}$
\State Run $W$ warmup steps with $\beta_i=\beta_{\mathrm{anchor}}$ for all $i$
\Comment{vanilla DPO}
\For{$k=0,1,2,\ldots$}
    \State $\mathcal P_k\leftarrow$ prompts covered by the next $N$ training steps
    \State $\bar\pi\leftarrow\pi_\theta$
    \Comment{fixed while $\mathcal P_k$ is scored}
    \State $s_i\leftarrow\operatorname{sd}_{v=1,\ldots,n}\left[\log\bar\pi(y_v\mid x_i)-\log\pi_{\mathrm{ref}}(y_v\mid x_i)\right]$ for all $i\in\mathcal P_k$
    \State $\hat s_i\leftarrow(1-\alpha)s_i+\alpha\operatorname{median}_{j\in\mathcal P_k}s_j$ for all $i\in\mathcal P_k$
    \State $\beta_i\leftarrow\beta_{\mathrm{anchor}}\,\hat s_i/\operatorname{median}_{j\in\mathcal P_k}\hat s_j$ for all $i\in\mathcal P_k$
    \For{each minibatch of $\mathcal P_k$}
        \State $\theta\leftarrow\theta-\eta\nabla_\theta\mathcal L_{\mathrm{KKT\text{-}DPO}}(\theta)$
        \Comment{Eq.~\ref{eq:loss}}
    \EndFor
\EndFor
\State \Return $\pi_\theta$
\end{algorithmic}
\end{algorithm}

\section{Standardized Reward Distributions Across Prompts}
\label{app:standardized-shape}

\begin{figure}[t]
    \centering
    \includegraphics[width=\textwidth]{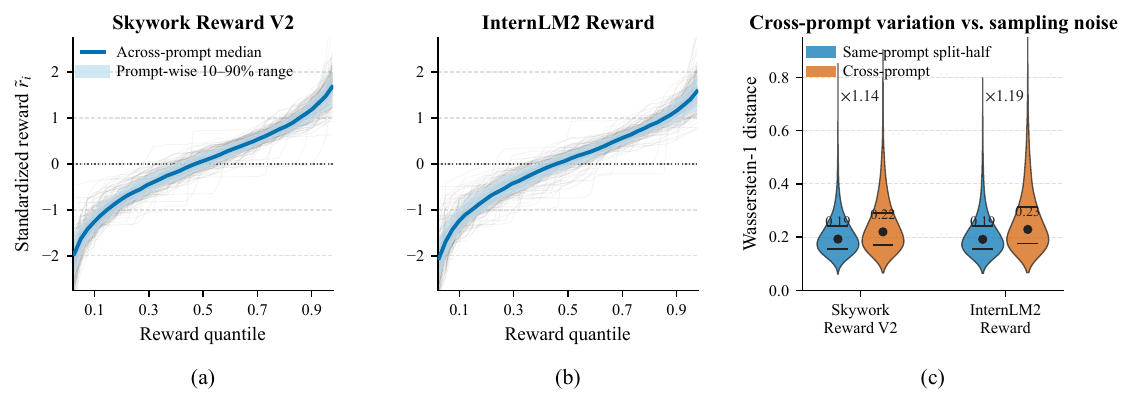}
    \caption{Standardized reward distributions across prompts for the Llama-3-8B-Instruct reference policy. (a) and (b) show empirical quantile functions computed from 64 responses for each of 256 prompts after within-prompt standardization. Thin gray curves denote individual prompts, while the blue curve and shaded band denote the across-prompt median and the pointwise tenth--ninetieth percentile range. (c) compares Wasserstein-1 distances between independently standardized 32-response halves of the same prompt and equally sized halves from different prompts over 100 random repetitions. The cross-prompt median is $1.14\times$ and $1.19\times$ the same-prompt baseline under Skywork Reward V2 and InternLM2 Reward, respectively, indicating that cross-prompt variation in standardized reward distributions is modest relative to sampling variation.}
    \label{fig:standardized-reward-shape}
\end{figure}

Corollary~\ref{cor:ratio} gives an exact proportionality when prompts share the same standardized reward distribution. This section examines whether that condition is a reasonable approximation under the reference policy. The analysis is separate from DPO and KKT-DPO training and does not use $s_i$, $\hat s_i$, $\beta_i$, or downstream evaluation results.

We select 256 prompts from the test split of \texttt{princeton-nlp/llama3-ultrafeedback}. The prompts are ranked by tokenized length under the reference tokenizer and divided into four empirical length quartiles, from each of which we sample 64 prompts without replacement using seed 20270915. For every prompt, we independently sample 64 responses from the frozen Meta-Llama-3-8B-Instruct reference checkpoint, giving 16{,}384 responses in total. Sampling uses temperature $1.0$, top-$p$ $1.0$, no top-$k$ truncation, repetition penalty $1.0$, and at most 1{,}024 new tokens. Each response is generated in a separate call with a deterministic prompt--sample-specific seed. Duplicate responses are retained because their frequencies represent probability mass under the empirical reference distribution.

Each response is then scored separately by two fixed external reward models, \texttt{Skywork-Reward-V2-Llama-3.1-8B}\footnote{https://huggingface.co/Skywork/Skywork-Reward-V2-Llama-3.1-8B} and \texttt{internlm2-7b-reward}\footnote{https://huggingface.co/internlm/internlm2-7b-reward}. For each model, we encode the complete prompt--response conversation using that model's own tokenizer and chat template and record the raw scalar reward-head output. We apply no sigmoid transformation, normalization, discretization, or averaging across reward models. All subsequent calculations are performed separately for the two reward models.

Let $r_{ij}^{(m)}$ be the score assigned by reward model $m$ to response $j$ for prompt $i$, where $M=64$. We standardize the scores independently within each prompt and reward model:
\begin{equation}
z_{ij}^{(m)}
=
\frac{r_{ij}^{(m)}-\bar r_i^{(m)}}{s_i^{(m)}},
\qquad
\bar r_i^{(m)}
=
\frac{1}{M}\sum_{j=1}^{M}r_{ij}^{(m)},
\qquad
s_i^{(m)}
=
\left[
\frac{1}{M}
\sum_{j=1}^{M}
\left(r_{ij}^{(m)}-\bar r_i^{(m)}\right)^2
\right]^{1/2}.
\label{eq:external-reward-standardization}
\end{equation}

Figure~\ref{fig:standardized-reward-shape}(a) and Figure~\ref{fig:standardized-reward-shape}(b) plot the empirical quantile function of $\{z_{ij}^{(m)}\}_{j=1}^{64}$ for every prompt. The thin gray curves represent the 256 individual prompts, while the blue curve and shaded band give the across-prompt median and the pointwise tenth--ninetieth percentile range.

To compare cross-prompt variation with finite-sample variation, Figure~\ref{fig:standardized-reward-shape}(c) constructs a same-prompt sampling baseline. In each of 100 repetitions, the 64 scores of every prompt are divided into two disjoint sets of 32, and each half is standardized using its own mean and standard deviation. For two equal-sized standardized samples $A$ and $B$, we compute the empirical one-dimensional Wasserstein distance
\begin{equation}
\widehat W_1(A,B)
=
\frac{1}{32}
\sum_{j=1}^{32}
\left|
z_{(j)}^{A}-z_{(j)}^{B}
\right|,
\label{eq:empirical-wasserstein}
\end{equation}
where $z_{(j)}$ denotes the $j$th order statistic. The same-prompt distribution compares the two halves of one prompt, whereas the cross-prompt distribution compares the first half of one prompt with the second half of a different prompt.

The median same-prompt and cross-prompt distances are $0.193$ and $0.220$ under Skywork Reward V2, and $0.192$ and $0.229$ under InternLM2 Reward. Thus, the cross-prompt median exceeds the same-prompt baseline by only $1.14\times$ and $1.19\times$, respectively. The standardized reward distributions are therefore not identical across prompts, but the remaining cross-prompt variation is modest relative to the finite-sample variation induced by 32 responses. The same pattern appears under two independently scaled reward models. These results support treating the standardized-shape factor $\Phi_i$ as approximately shared across prompts in this setting, rather than requiring the exact equality in Corollary~\ref{cor:ratio}.

\section{Detailed Experimental Results}
\label{app:results}

\subsection{Reasoning, mathematics, coding, and instruction-following tasks}

Figure~\ref{fig:downstream_results} in Section~\ref{sec:exp-reasoning} summarizes the results on reasoning, mathematics, coding, and instruction-following tasks. Table~\ref{tab:math-reasoning} and Table~\ref{tab:coding-instruction} report the corresponding scores in full.

\begin{table}[t]
\caption{Mathematics and reasoning benchmarks. A down arrow marks a score below the corresponding SFT model.}
\label{tab:math-reasoning}
\centering
\small
\setlength{\tabcolsep}{4pt}
\renewcommand{\arraystretch}{1.05}
\begin{tabular*}{\textwidth}{@{\extracolsep{\fill}}llrrrrrr@{}}
\toprule
Model & Method & MATH & TheoremQA & SVAMP & ASDiv & GSM-Plus & BBH \\
\midrule
\multirow{4}{*}{\shortstack[l]{Llama-3-Instruct\\(8B)}}
& SFT
& 26.24 & 14.12 & 74.4 & 75.73 & 48.70 & 71.77 \\
& DPO
& 24.70$\downarrow$ & 17.25 & 78.2 & 83.33 & 54.66 & 72.14 \\
& MallowsPO-$\theta$
& $26.06\downarrow$
& 16.38
& 78.40
& 85.00
& 54.96
& 72.27 \\
& \textbf{KKT-DPO}
& \textbf{28.38} & \textbf{19.25} & \textbf{79.0}
& \textbf{86.08} & \textbf{55.05} & \textbf{73.61} \\
\midrule
\multirow{4}{*}{\shortstack[l]{Mistral-Instruct-v0.2\\(7B)}}
& SFT
& 10.28 & 8.88 & 46.7 & 59.39 & 26.13 & 60.80 \\
& DPO
& 11.10 & 11.50 & 62.4 & 67.64 & 32.09 & 63.40 \\
& MallowsPO-$\theta$
& 10.62
& 10.75
& 62.90
& 66.99
& 30.85
& 63.41 \\
& \textbf{KKT-DPO}
& \textbf{11.62} & \textbf{11.63} & \textbf{63.7}
& \textbf{69.58} & \textbf{32.44} & \textbf{65.23} \\
\bottomrule
\end{tabular*}
\end{table}

\begin{table}[t]
\caption{Coding and instruction-following benchmarks. We report prompt-level strict accuracy for IFEval; full IFEval results are reported in Table~\ref{tab:ifeval}. The best scores are in \textbf{bold}, and a down arrow marks a score below the corresponding SFT model. Avg is the arithmetic mean over the ten reasoning, mathematics, coding, and instruction-following tasks reported in Tables~\ref{tab:math-reasoning} and~\ref{tab:coding-instruction}.}
\label{tab:coding-instruction}
\centering
\small
\setlength{\tabcolsep}{4pt}
\renewcommand{\arraystretch}{1.05}
\begin{tabular*}{\textwidth}{@{\extracolsep{\fill}}llrrrrr@{}}
\toprule
Model & Method & HumanEval & LeetCode & MBPP & IFEval & Avg \\
\midrule
\multirow{4}{*}{\shortstack[l]{Llama-3-Instruct\\(8B)}}
& SFT & 53.66 & 10.00 & 51.13 & 61.74 & 48.75 \\
& DPO & 54.27 & 11.67 & 51.13 & 62.66 & 51.00 \\
& MallowsPO-$\theta$
& $53.04\downarrow$
& $8.89\downarrow$
& 51.37
& 62.85
& 50.92 \\
& \textbf{KKT-DPO} & \textbf{58.54} & \textbf{16.11} & \textbf{60.90} & \textbf{64.14} & \textbf{54.11} \\
\midrule
\multirow{4}{*}{\shortstack[l]{Mistral-Instruct-v0.2\\(7B)}}
& SFT & 25.61 & 5.56 & 31.83 & 40.48 & 31.57 \\
& DPO & 29.88 & 3.33$\downarrow$ & 32.83 & 41.77 & 35.59 \\
& MallowsPO-$\theta$
& 31.09
& $4.44\downarrow$
& 34.08
& 42.70
& 35.78 \\
& \textbf{KKT-DPO} & \textbf{31.71} & \textbf{7.22} & \textbf{34.84} & \textbf{48.43} & \textbf{37.64} \\
\bottomrule
\end{tabular*}
\end{table}

Across the results in Table~\ref{tab:math-reasoning} and Table~\ref{tab:coding-instruction}, KKT-DPO improves over DPO on every reported reasoning, mathematics, coding, and instruction-following task for both model families. The ten-task average increases from 51.00 to 54.11 for Llama-3 and from 35.59 to 37.64 for Mistral. KKT-DPO also exceeds MallowsPO-$\theta$ on all ten tasks for both
backbones. The ten-task averages of MallowsPO-$\theta$ are 50.92 for
Llama-3 and 35.78 for Mistral.

We add training seeds 43 and 44 to the original seed 42 and compare
DPO and KKT-DPO using matched seeds on Llama-3 MBPP and Mistral IFEval
prompt-level strict accuracy. Table~\ref{tab:three-seed-validation}
reports means and sample standard deviations over the three runs.
Matched-seed improvements are computed before rounding and are positive
for every seed in both comparisons.

\begin{table}[t]
\caption{Three-seed validation of the highlighted downstream gains.
DPO and KKT-DPO scores are percentages; improvements are percentage
points. Values are means $\pm$ sample standard deviations over seeds
42, 43, and 44. Improvements are computed from unrounded per-seed scores.}
\label{tab:three-seed-validation}
\centering
\small
\setlength{\tabcolsep}{6pt}
\begin{tabular}{lccc}
\toprule
Comparison & DPO & KKT-DPO & Matched-seed improvement \\
\midrule
Llama-3 / MBPP
& 51.29$\pm$1.26
& 60.82$\pm$0.63
& \textbf{+9.52$\pm$1.89} \\
Mistral / IFEval P-strict
& 41.90$\pm$0.38
& 48.49$\pm$0.47
& \textbf{+6.59$\pm$0.83} \\
\bottomrule
\end{tabular}
\end{table}

\subsection{Complete IFEval results}

Table~\ref{tab:ifeval} reports all four IFEval metrics for both model families and complements the prompt-level strict scores shown in Table~\ref{tab:coding-instruction}.

\begin{table}[t]
\caption{IFEval instruction-following results. P and I denote prompt- and instruction-level metrics, respectively.}
\label{tab:ifeval}
\centering
\small
\begin{tabular}{llrrrr}
\toprule
Model & Method & P-strict & I-strict & P-loose & I-loose \\
\midrule
\multirow{3}{*}{Llama-3}
& SFT & 61.74 & 71.94 & 72.64 & 80.82 \\
& DPO & 62.66 & 72.78 & 71.35 & 79.98 \\
& \textbf{KKT-DPO} & \textbf{64.14} & \textbf{73.14} & \textbf{73.38} & \textbf{80.82} \\
\midrule
\multirow{3}{*}{Mistral}
& SFT & 40.48 & 52.16 & 48.24 & 60.55 \\
& DPO & 41.77 & 53.72 & 48.98 & 61.39 \\
& \textbf{KKT-DPO} & \textbf{48.43} & \textbf{59.83} & \textbf{54.16} & \textbf{64.87} \\
\bottomrule
\end{tabular}
\end{table}

Consistent with the summary in Table~\ref{tab:coding-instruction}, KKT-DPO improves over DPO on all reported IFEval metrics.

\subsection{Additional open-ended statistics}

Table~\ref{tab:output-length} supplements the open-ended results in Table~\ref{tab:open-ended} with the average response length and the standard error of the AlpacaEval raw win rate.

\begin{table}[t]
\caption{Average response length and standard error of the raw win rate over the 805 AlpacaEval~2 prompts used in Table~\ref{tab:open-ended}. Average length is measured in characters; win-rate standard errors are measured in percentage points.}
\label{tab:output-length}
\centering
\small
\setlength{\tabcolsep}{6pt}
\begin{tabular}{lrrrr}
\toprule
& \multicolumn{2}{c}{Llama-3-8B-Instruct} & \multicolumn{2}{c}{Mistral-7B-Instruct-v0.2} \\
\cmidrule(lr){2-3}\cmidrule(lr){4-5}
Method & Avg. length & WR SE (pp) & Avg. length & WR SE (pp) \\
\midrule
SFT & 1995 & 1.4622 & 1666 & 1.2108 \\
DPO & 1991 & 1.6178 & 1681 & 1.2762 \\
IPO & 2042 & 1.5391 & 1788 & 1.4427 \\
SimPO & 1831 & 1.5737 & 1647 & 1.2602 \\
$\beta$-DPO & 1986 & 1.5479 & 2002 & 1.4687 \\
$\varepsilon$-DPO & 1985 & 1.6094 & 1677 & 1.3976 \\
MallowsPO-$\theta$ & 1958 & 1.5899 & 2000 & 1.4915 \\
\textbf{KKT-DPO} & 1919 & 1.5887 & 1846 & 1.4434 \\
\bottomrule
\end{tabular}
\end{table}

The official evaluator computes the raw win rate as the mean of the prediction-level win/loss/tie scores multiplied by 100, and its standard error as the standard error of those scores multiplied by 100. The length-controlled AlpacaEval~2 metric remains the primary comparison because different methods produce responses of different average lengths. Relative to DPO, KKT-DPO is 72 characters shorter for Llama-3 and 165 characters longer for Mistral.

\subsection{Realized-divergence measurement protocol}
\label{app:divergence-measurement}

This section gives the measurement protocol underlying Figure~\ref{fig:mechanism-analysis} in Section~\ref{sec:exp-mechanism}.

\paragraph{Coefficient sweep.}
Figure~\ref{fig:mechanism-analysis}(c) and~\ref{fig:mechanism-analysis}(d) measure
divergence on a fixed set of 500 prompts drawn with seed 42 from the 1{,}961-prompt test split of
UltraFeedback, held out from training and reused for every checkpoint. For each prompt we draw eight
responses from the trained policy by ancestral sampling with temperature $1.0$, $\mathrm{top\_p}=1.0$,
$\mathrm{top\_k}=0$, and at most 2{,}048 new tokens, giving 4{,}000 responses per checkpoint. The
reference model is Llama-3-8B-Instruct, and both models score the same generated responses. Log
probabilities are accumulated over response tokens only, including EOS and excluding prompt tokens,
using natural logarithms. The per-prompt divergence is
$K_i=\frac{1}{8}\sum_{m=1}^{8}[\log\pi_\theta(y_{im}\mid x_i)-\log\pi_{\mathrm{ref}}(y_{im}\mid x_i)]$,
a sequence-level quantity in nats, and the reported value is the mean of $K_i$ over the 500 prompts
without clipping. Model computation uses BF16, and logits are converted to FP32 before the
log-probability evaluation. Every response terminates at EOS and none reaches the token limit, so the
estimate is free of truncation. We repeat the measurement for DPO at
$\beta\in\{0.005,0.01,0.05\}$ and for KKT-DPO at $\beta_{\mathrm{anchor}}\in\{0.005,0.01,0.05\}$.

\paragraph{Divergence by estimated dispersion.}
Figure~\ref{fig:mechanism-analysis}(b) uses training prompts rather than the held-out set,
because the quintiles are defined by the $\hat s_i$ values recorded during the KKT-DPO run. That run
covers 59{,}776 unique prompts of the \texttt{llama3-ultrafeedback} train split over 467 steps, which
form five pools under the refresh schedule of Section~\ref{sec:rule}. Within each pool we sort prompts
by the logged $\hat s_i$, break ties by row index, split them into quintiles, and merge matching
quintiles across pools. We sort by $\hat s_i$ rather than by $\beta_i$ to define
dispersion quintiles directly; the adaptive allocation in
Eq.~\ref{eq:rule} preserves their ordering within each pool. We then draw 100 prompts per quintile with seed
42 without replacement. DPO and KKT-DPO are evaluated on the same 500 prompts under the same quintile
assignment, both at coefficient $0.01$ and at the same training step. Responses and log probabilities
follow the protocol above. Each curve is normalized by its own mean over these prompts, so the panel
compares the shape of the allocation rather than its level. The two checkpoints are matched by training
step and not by divergence budget.

\paragraph{Coefficient trace.}
Figure~\ref{fig:mechanism-analysis}(a) is taken directly from the training log of the same KKT-DPO
run and contains one $\beta_i$ value per covered prompt. The plotted trace is an evenly spaced subset
together with the observed extrema, chosen for legibility at this figure size.

\subsection{Additional backbone: Qwen3.5-4B}
\label{app:qwen-results}

We additionally evaluate Qwen3.5-4B using
\texttt{HuggingFaceH4/ultrafeedback\_binarized}\footnote{https://huggingface.co/datasets/HuggingFaceH4/ultrafeedback\_binarized}, which contains 61,135
training preference pairs and 2,000 validation pairs.
Training follows the Zephyr/alignment-handbook recipe, with one epoch,
an effective batch size of 128, cosine learning-rate decay, and a warmup
ratio of 0.1. DPO and KKT-DPO use a learning rate of $5\times10^{-7}$
and a coefficient or anchor of 0.01. Other baselines use their
method-specific configurations. We use BF16 and gradient checkpointing, with a maximum sequence length of 2,048 tokens and a maximum prompt length of 1,800 tokens. The training seed is 42, and thinking is disabled.

\begin{table}[t]
\caption{Open-ended results on Qwen3.5-4B. All scores are percentages.
The highest reported scores are in bold.}
\label{tab:qwen-open-ended}
\centering
\small
\setlength{\tabcolsep}{7pt}
\begin{tabular}{lrrrr}
\toprule
& \multicolumn{2}{c}{AlpacaEval v2.0}
& \multicolumn{2}{c}{Arena-Hard} \\
\cmidrule(lr){2-3}\cmidrule(lr){4-5}
Method & LC & WR & SC & WR \\
\midrule
SFT
& 41.91 & 50.43 & 73.7 & 63.3 \\
DPO
& 44.32 & 51.35 & 77.7 & 68.5 \\
IPO
& 44.26 & 51.79 & 76.3 & 67.2 \\
SimPO
& 46.88 & 53.68 & 78.5 & 68.9 \\
$\beta$-DPO
& 46.10 & 52.47 & 76.6 & 66.1 \\
$\varepsilon$-DPO
& 46.03 & 51.63 & 77.9 & 69.1 \\
MallowsPO-$\theta$
& 46.95 & 53.25 & 78.9 & 69.5 \\
KKT-DPO
& \textbf{47.13} & \textbf{55.75}
& \textbf{79.4} & \textbf{70.3} \\
\bottomrule
\end{tabular}
\end{table}

Table~\ref{tab:qwen-open-ended} shows that KKT-DPO attains the highest
reported scores on all four metrics. Relative to DPO, it improves
AlpacaEval v2.0 LC and WR by 2.81 and 4.40 percentage points, and
Arena-Hard SC and WR by 1.70 and 1.80 points.
These results extend the evaluation to an additional backbone.

\section{Hyperparameter Sensitivity}
\label{app:sensitivity}

This section reports sensitivity analyses for the main KKT-DPO hyperparameters on Llama-3-8B-Instruct. Unless varied, the defaults are $\beta_{\mathrm{anchor}}=0.01$, $\alpha=2/3$, $N=100$, and $n=5$. Table~\ref{tab:sensitivity} summarizes all results.

\begin{table}[t]
\caption{Sensitivity to the main KKT-DPO hyperparameters on Llama-3-8B-Instruct. Unless varied, the defaults are $\beta_{\mathrm{anchor}}=0.01$, $\alpha=2/3$, $N=100$, and $n=5$.}
\label{tab:sensitivity}
\centering
\small
\setlength{\tabcolsep}{8pt}
\renewcommand{\arraystretch}{1.05}
\begin{tabular}{llrr}
\toprule
Hyperparameter & Value & AE2 LC & AE2 WR \\
\midrule
\multirow{3}{*}{$\beta_{\mathrm{anchor}}$}
& 0.005 & 42.44 & 41.07 \\
& \textbf{0.01} & \textbf{44.65} & \textbf{43.91} \\
& 0.05 & 38.86 & 37.81 \\
\midrule
\multirow{3}{*}{$\alpha$}
& 0 & 40.88 & 40.01 \\
& $1/3$ & 42.30 & 41.91 \\
& \textbf{$2/3$} & \textbf{44.65} & \textbf{43.91} \\
\midrule
\multirow{3}{*}{$N$}
& 1 & 40.39 & 39.87 \\
& 50 & 41.92 & 40.06 \\
& \textbf{100} & \textbf{44.65} & \textbf{43.91} \\
\midrule
\multirow{3}{*}{$n$}
& 1 & 41.69 & 40.88 \\
& 3 & 42.54 & 41.64 \\
& \textbf{5} & \textbf{44.65} & \textbf{43.91} \\
\bottomrule
\end{tabular}
\end{table}

\subsection{Anchor and shrinkage}

Table~\ref{tab:sensitivity} shows that the preferred anchor scale is consistent with the coefficient selected for vanilla DPO. Increasing $\beta_{\mathrm{anchor}}$ from 0.005 to 0.01 improves both metrics, whereas 0.05 lowers AE2 LC by 5.79 points relative to the default.

The same table also shows that substantial shrinkage is beneficial when only five reference responses are available per prompt. Without shrinkage, sampling noise enters the coefficients directly and AE2 LC is 3.77 points below the default. The intermediate value $\alpha=1/3$ also underperforms the default.

For fixed estimates, Eq.~\ref{eq:shrink} contracts deviations from
the pool median while preserving ordering. The comparison supports
shrinkage under finite-sample estimation, but does not isolate sampling
noise as the sole cause of the performance difference.

\subsection{Snapshot refresh and reference samples}

Table~\ref{tab:sensitivity} further shows that refreshing the lagged snapshot too frequently is less effective in this setting. Refreshing every step gives an AE2 LC score 4.26 points below the default, and among the tested values $N=100$ performs best.

Here, $N$ controls both the snapshot refresh interval and the
median-normalization pool size. At $N=1$, the snapshot refreshes every
step using a single-batch pool, so the comparison does not isolate
either factor.

Finally, performance improves across the tested numbers of cached reference responses per prompt. The $n=1$ configuration makes the within-prompt standard deviation zero and therefore recovers vanilla DPO, matching the corresponding ablation in Table~\ref{tab:ablations}. Among the tested values, $n=5$ performs best. Larger values were not evaluated and would increase both offline generation cost and lagged-policy scoring cost.

\section{Computational Cost}
\label{app:cost}

All timing measurements use 8 AMD Instinct MI308X GPUs with 192\,GB of memory per GPU.

KKT-DPO does not add a second backward pass or otherwise change the DPO gradient computation. Its measured training time includes periodic no-gradient scoring by the lagged policy snapshot. Vanilla DPO training takes 4.959 wall-clock hours (39.672 GPU-hours), whereas KKT-DPO training takes 5.882 wall-clock hours (47.056 GPU-hours). Relative to vanilla DPO, the measured training increase is therefore 0.923 wall-clock hours. 

Reference-policy sampling is a separate offline preprocessing step. It takes approximately 20 wall-clock hours, or 160 GPU-hours, and is performed once for a given reference model and set of training prompts. The coefficient calculation itself is negligible relative to generation and model scoring.

The open-ended training sets already release five on-policy responses per prompt
(Appendix~\ref{app:training}), and those responses are drawn from the same reference model that
KKT-DPO uses. Reusing them in Eq.~\ref{eq:readout} would therefore meet the sampling requirement of
Eq.~\ref{eq:sigma-s} and would remove the 160 GPU-hours of offline generation entirely. We
nevertheless draw fresh responses from $\pi_{\mathrm{ref}}$, for three reasons. First, the released
preference pair $(y_w,y_l)$ is selected from those same five responses, so reusing them would make
the readout share responses with the loss it scales, whereas independent samples keep the
coefficient estimate separate from the pair it is applied to. Second, reuse caps the number of
cached responses at five and fixes their decoding configuration, whereas sampling leaves both $n$
and the decoding configuration under our control and is what allows the sensitivity to $n$ reported
in Table~\ref{tab:ablations} and Appendix~\ref{app:sensitivity}. Third, a preference corpus need not
supply on-policy responses at all: \texttt{UltraInteract\_pair} in the reasoning, mathematics,
coding, and instruction-following setting does not, so sampling from the reference model keeps a
single pipeline across both settings. We report this cost in full so that the two options can be
compared. Because Eq.~\ref{eq:readout} constrains only the policy from which the cached responses
are drawn, a practitioner whose preference dataset already supplies responses from the reference
model in use can skip this step without altering the method.

\section{Validation of Scale Estimation}
\label{app:validation_of_scale_estimation}

For a lagged snapshot approximately following a prompt-specific
exponential tilt with effective scale $\tau_i$, the population identity
in Eq.~\ref{eq:sigma-s} suggests $s_i\approx\sigma_i/\tau_i$, so
\[
\frac{s_i}{s_j}
\approx
\frac{\sigma_i}{\sigma_j}\frac{\tau_j}{\tau_i}.
\]
Departures of $\tau_i/\tau_j$ from unity therefore distort relative-scale
estimation, alongside finite-sample and policy-approximation errors.
The practical estimator assumes approximately common effective scales
within each pool. Here, $\beta_i$ is the preference-loss coefficient,
whereas $\tau_i$ describes the snapshot's effective reward scaling.
Each pool is scored before its own policy updates, so its assigned
coefficients do not imply that the snapshot has already reached the
corresponding prompt-specific optima. This ordering motivates, but does
not establish, the approximation. The following experiments examine
agreement with a common-coefficient checkpoint and with exact
KKT-optimal multipliers.

\subsection{Comparison with a common-coefficient checkpoint}

We compare the step-400 Llama-3-8B-Instruct KKT-DPO snapshot with
a step-400 DPO checkpoint trained at $\beta=0.01$.
Both runs use the same training data, hyperparameters, and learning-rate
schedule, but different sample orders. We evaluate
Eq.~\ref{eq:readout} on the 256 held-out prompts used in
Appendix~\ref{app:standardized-shape}, using the same five reference
responses per prompt and identical numerical settings.
Each method's estimates are normalized by its own median over the
evaluated prompts.

Spearman correlation measures agreement in prompt ordering.
For each prompt, fold discrepancy is the larger normalized estimate
divided by the smaller; values closer to one indicate closer normalized
magnitudes. P90 denotes the 90th percentile of these discrepancies.

\begin{table}[t]
\caption{Agreement between scale estimates from step-400 KKT-DPO and
common-coefficient DPO checkpoints on 256 held-out prompts.
Each checkpoint's estimates are normalized by their own median.}
\label{tab:checkpoint-scale-agreement}
\centering
\small
\setlength{\tabcolsep}{8pt}
\begin{tabular}{lccc}
\toprule
Comparison & Spearman & Median fold & P90 fold \\
\midrule
KKT-DPO vs.\ DPO
& 0.9765 & 1.108 & 1.287 \\
\bottomrule
\end{tabular}
\end{table}

The estimates agree closely in ordering and normalized magnitude.
This supports consistency with a common-coefficient checkpoint, but does
not directly establish recovery of the unknown reward standard deviations
or equality of effective reward scales across prompts.

\subsection{Known-reward coefficient recovery}
\label{app:known-reward}

\paragraph{Data and reward construction.}
The training set contains 38,400 prompts, each with 64 candidate
responses. For each prompt, the full-support categorical reference
distribution is obtained by applying softmax to 64 independent
$\mathcal{N}(0,1)$ logits. For prompt features $u_i$ and
candidate-response features $v_{ij}$, we construct a shared reward map
\[
h_{ij}=v_{ij}^{\top}Bu_i+w^{\top}v_{ij},
\]
where the entries of the fixed parameters $B$ and $w$ are independently
sampled from $\mathcal{N}(0,1/16)$.
Let $q_i$ denote the reference distribution. Rewards are centered and
scaled under $q_i$:
\[
r_{ij}=\mu_i+\sigma_i
\frac{h_{ij}-\mathbb{E}_{q_i}[h_i]}
{\operatorname{sd}_{q_i}(h_i)}.
\]
Consequently, the reference reward mean and standard deviation are
exactly $\mu_i$ and $\sigma_i$. We sample
$\mu_i\sim\mathcal{N}(0,1)$ and generate positive scales through an
exponentiated fixed projection of prompt features. The training scales
have median one and a log-scale standard deviation of 0.6.
The construction does not explicitly impose identical standardized
reward distributions.

\paragraph{Preference sampling and training.}
Each preference pair contains two distinct candidates sampled from
the reference distribution, with its label drawn according to the
Bradley--Terry probability determined by their known reward difference.
Separately, we cache five reference responses per prompt for practical
scale estimation. The complete 64-response support is used for exact
distributional calculations. Coefficient estimation uses lagged
snapshots, pool-wise median anchoring, and default shrinkage.
Table~\ref{tab:known-reward-setup} reports the training configuration.

\begin{table}[t]
\caption{Training configuration of the controlled known-reward experiment.
The synthetic refresh interval is $N=54$, rather than the LLM default
of 100.}
\label{tab:known-reward-setup}
\centering
\small
\begin{tabular}{p{0.29\textwidth}p{0.63\textwidth}}
\toprule
Setting & Value \\
\midrule
Training prompts & 38,400 \\
Candidates per prompt & 64 \\
Cached reference responses & $n=5$ per prompt \\
Policy parameterization
& $\pi_\theta(j\mid x_i)\propto
q_{ij}\exp(g_\theta(u_i,v_{ij}))$ \\
Network input
& $[u_i,\ v_{ij},\ \operatorname{vec}(u_iv_{ij}^{\top})]$ \\
Network
& Two hidden ReLU layers, each of width 128 \\
Initialization
& Zero-initialized output layer; initial policy equals the reference \\
Optimizer & Adam \\
Learning rate & $0.001$ \\
Batch size & 128 \\
Training duration & One epoch, 300 steps \\
Warmup & 30 common-coefficient steps \\
Post-warmup schedule & Five pools of 54 steps each \\
Snapshot refresh interval & $N=54$ \\
Shrinkage & $\alpha=2/3$ \\
Anchor & $\beta_{\mathrm{anchor}}=1$ \\
Training runs & One seed \\
Common KL budget & $K=0.458155$ \\
Budget calibration
& Median exact training multiplier equals
$\beta_{\mathrm{anchor}}=1$ \\
\bottomrule
\end{tabular}
\end{table}

\paragraph{Exact multipliers.}
For each prompt, we numerically solve
\[
D_{\mathrm{KL}}
\left(\pi_i^{\beta_i^\star}\Vert q_i\right)=K,
\qquad
\pi_i^\beta(j)
=
\frac{q_{ij}\exp(r_{ij}/\beta)}
{\sum_{k=1}^{64}q_{ik}\exp(r_{ik}/\beta)}.
\]
The calculation uses the complete response support. We set
$K=0.458155$ so that the median exact training multiplier equals
the anchor of one. Absolute comparisons therefore use an anchor-matched
budget rather than test independent recovery of the overall scale.

\paragraph{Metrics.}
Spearman correlation measures ranking agreement; we report its mean
across pools and its pooled value. Fold discrepancy is
$\max(a/b,b/a)$, with values closer to one indicating closer magnitudes.
Relative fold compares estimated and exact coefficients after
independently normalizing each by its own within-pool median.
Absolute fold compares their unnormalized values under the anchor-matched
budget. P90 denotes the 90th percentile.

\begin{table}[t]
\caption{Agreement with exact KKT-optimal multipliers in the known-reward
experiment. The $\alpha=0$ allocation is computed post hoc from the same
lagged estimates collected during default training; it is not a
separately trained model. Fold discrepancies closer to one indicate
closer magnitudes.}
\label{tab:known-reward-results}
\centering
\small
\setlength{\tabcolsep}{5pt}
\begin{tabular}{lcccc}
\toprule
& \multicolumn{2}{c}{Spearman}
& Relative fold & Absolute fold \\
\cmidrule(lr){2-3}
Allocation & Mean within-pool & Pooled
& Median / P90 & Median / P90 \\
\midrule
$\alpha=0$ (post hoc)
& 0.977 & 0.978
& 1.123 / 1.378
& 1.125 / 1.278 \\
$\alpha=2/3$ (default)
& 0.977 & 0.978
& 1.295 / 1.360
& 1.196 / 1.361 \\
\bottomrule
\end{tabular}
\end{table}

Table~\ref{tab:known-reward-results} shows strong ranking agreement
and approximate magnitude agreement with the exact multipliers in this
controlled setting. The post-hoc comparison isolates the direct effect
of shrinkage at fixed lagged estimates. Default shrinkage preserves
within-pool ordering, but does not uniformly reduce the reported
magnitude discrepancies.


\end{document}